\documentclass[sigconf,pbalance]{acmart}
\AtBeginDocument{%
  }

\copyrightyear{2027}
\acmYear{2027}
\setcopyright{cc}
\setcctype{by}
\acmConference[KDD 2027]{Proceedings of the 33rd ACM SIGKDD Conference on Knowledge Discovery and Data Mining V.1}{August 1--5, 2027}{San Jose, CA, USA.}
\acmBooktitle{Proceedings of the 33rd ACM SIGKDD Conference on Knowledge Discovery and Data Mining V.1 (KDD 2027), August 1--5, 2027, San Jose, CA, USA}
\acmISBN{979-8-4007-3134-1/2027/08}
\acmDOI{10.1145/3862868.3871646}
\usepackage{stfloats}

\makeatletter\@ifundefined{org@makecol}{\let\org@makecol\org@makecol@stfloats}{}\makeatother

\makeatletter
\@ifundefined{if@ACM@corresponding@present}{\newcommand{\eqcontribmark}{1}}{\newcommand{\eqcontribmark}{2}}
\makeatother
\usepackage{cleveref}
\usepackage{multirow}
\usepackage{algorithm}
\usepackage{enumitem}
\usepackage{algorithmic}
\usepackage{colortbl}
\definecolor{groupgray}{RGB}{232,236,241}

\definecolor{takeawaybg}{RGB}{240,242,246} \newcounter{takeaway} \newcommand{\takeaway}[1]{\refstepcounter{takeaway} \par\addvspace{1ex} \noindent \colorbox{takeawaybg}{\parbox{\dimexpr\columnwidth-2\fboxsep\relax}{\small\textbf{Takeaway \thetakeaway.} \emph{#1}}}}

\usepackage{pifont}
\makeatletter
\providecommand{\correspondingauthor}{%
  \if@ACM@anonymous\else
    \g@addto@macro\addresses{\@correspondingauthormark}%
  \fi}
\providecommand{\@correspondingauthormark}{%
  \g@addto@macro\@currentauthors{%
    \advance\hfuzz by 5pt\relax\textsuperscript{\ding{41}}\relax}}
\makeatother

\begin{document}

\title{Does Multi-Task Learning Work for Crystals? A Systematic Study and a Knowledge-Guided Mixture-of-Experts}

\author{Jianan Nie}
\authornote{Both authors contributed equally to this research.}
\email{jianan@vt.edu}

\affiliation{%
  \department{Department of Computer Science}
  \institution{Virginia Tech}
  \city{Blacksburg}
  \state{Virginia}
  \country{USA}
}

\author{Peiyao Xiao}
\authornotemark[\eqcontribmark]
\email{peiyaoxi@buffalo.edu}

\affiliation{%
  \department{Computer Science and Engineering}
  \institution{University at Buffalo}
  \city{Buffalo}
  \state{New York}
  \country{USA}
}

\author{Kaiyi Ji}
\email{kaiyiji@buffalo.edu}

\affiliation{%
  \department{Computer Science and Engineering}
  \institution{University at Buffalo}
  \city{Buffalo}
  \state{New York}
  \country{USA}
}

\author{Peng Gao}\correspondingauthor
\email{penggao@vt.edu}

\affiliation{%
  \department{Department of Computer Science}
  \institution{Virginia Tech}
  \city{Blacksburg}
  \state{Virginia}
  \country{USA}
}

\renewcommand{\shortauthors}{Jianan Nie, Peiyao Xiao, Kaiyi Ji, and Peng Gao}

\begin{abstract}

Crystal property prediction is essential for accelerating materials discovery across applications in energy, catalysis, and electronics. While recent approaches have made significant progress on this problem, they predominantly follow a \emph{single-task learning} (STL) paradigm, training one model per property. The cost of characterizing a material thus scales linearly with the number of properties, and the physical coupling among properties is ignored. Multi-task learning (MTL) is the principled alternative, yet it has not been systematically explored for crystalline materials. In this paper, we present, to the best of our knowledge, the first systematic study of MTL for crystal multi-property prediction, covering representative scalarization, gradient-manipulation, and Mixture-of-Experts (MoE) methods on three major benchmarks (SNUMAT, JARVIS-DFT, and Materials Project) spanning 18 properties. Our study reveals a pronounced efficiency-performance trade-off among existing MTL methods. Scalarization methods do not perform reliably across datasets, while gradient-manipulation methods incur substantial computational costs without consistently achieving better accuracy. MoE, although architecturally the best fit for scaling to many properties, underdelivers because its purely data-driven routing is blind to task relations. Motivated by these observations, we further analyze inter-property relationships from both physical-chemical principles and label-space correlations, and encode the resulting physical knowledge into MoE routing through a hierarchical grouping strategy. The resulting model, \textit{GroupMoE}, is a plug-and-play architecture that routes each property through a group-specific sub-MoE complemented by shared experts. It consistently outperforms the evaluated MTL methods across all three benchmarks, achieving the lowest overall performance degradation relative to STL, measured by $\Delta m\%$ (1.92 on SNUMAT, 25.60 on JARVIS-DFT, and 35.99 on Materials Project), while training over $3\times$ faster than separate per-property models. 
Code is available at: https://github.com/peng-gao-lab/GroupMoE.

\end{abstract}



\maketitle

\section{Introduction}\label{sec:intro}

Material property prediction, estimating electronic, thermodynamic, structural, and magnetic characteristics from a material's atomic structure, is a cornerstone of AI-driven materials discovery \citep{meredig2014combinatorial, ramprasad2017machine, ashcroft1976solid}. Though density functional theory (DFT) has provided significant advances, its computational cost limits scalability \citep{jones2015density}. Thus, recent machine learning models, such as Graph Neural Networks (GNNs) and transformers, have been explored for predicting material properties \citep{xie2018crystal, louis2020graph, lin2023efficient, yan2024complete, ito2025crystalframer, nie2025recinet}. Despite their effectiveness, these models universally follow a \emph{single-task learning (STL) paradigm}, training one model per property. Meanwhile, materials databases track multiple properties per material, and real-world materials design requires simultaneous estimates of many of them for a full characterization. Under STL, per-property training scales linearly in compute and storage and becomes prohibitive as property catalogs expand. Moreover, material properties are physically coupled through the shared atomic structure, yet independent per-property training provides no mechanism to exploit this coupling. There is therefore a compelling need for \textit{multi-property prediction} models that simultaneously estimate multiple properties while exploiting their underlying physical relationships.
\begin{figure}[!t]
\centering

\includegraphics[width=0.93\columnwidth]{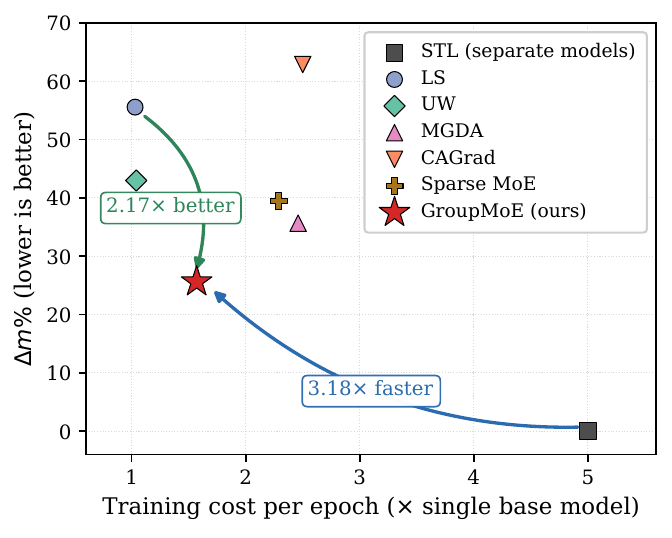}
\caption{Efficiency-performance trade-off of multi-property prediction on JARVIS-DFT: overall performance drop relative to STL ($\Delta m\%$) versus training cost per epoch relative to a single base model. Points closer to the lower-left corner indicate a more favorable trade-off.
}
\Description{Scatter plot of the overall performance drop relative to single-task learning (Delta m percent, lower is better) against the training cost per epoch for MTL methods on JARVIS-DFT. Separate STL models have zero drop at five times the cost of one model. LS and UW cost about one model with drops of about 56 and 43. MGDA and CAGrad cost about 2.5 models with drops of about 36 and 63. Sparse MoE costs about 2.3 models with a drop of about 39. GroupMoE costs about 1.6 models with a drop of 25.6, closest to the lower-left corner.}
\label{fig:tradeoff}
\end{figure}

A principled framework for multi-property prediction is multi-task learning (MTL). In the broader machine learning literature, MTL methods largely fall into three families. \emph{Scalarization-based} methods, such as linear scalarization (LS) and uncertainty weighting (UW)~\citep{kendall2018multi}, optimize a weighted combination of task losses, but suffer from gradient conflict when tasks have competing objectives~\citep{xiao2025ldc}. \emph{Gradient-manipulation} methods such as MGDA and CAGrad~\citep{desideri2012multiple, liu2021conflict} mitigate this issue by explicitly resolving per-task gradient conflicts, but require computing all task gradients at every iteration, incurring overhead that scales poorly as the number of properties grows. A third, \emph{architectural} direction is the Mixture-of-Experts (MoE)~\citep{shazeer2017outrageously, fan2022m3vit}, which improves representation flexibility through input-dependent routing over a sparse subset of experts, mitigating severe gradient conflict without computing per-task gradients. 
However, to the best of our knowledge, MTL has \emph{not} been systematically explored in the context of crystal property prediction: it remains unclear how these paradigms behave on materials data, and which of them, if any, is suited to the domain.

Answering these questions is not a straightforward transfer of general-domain MTL methods, because crystal multi-property prediction presents distinct domain challenges. Target properties span heterogeneous physical categories, including electronic, thermodynamic, structural, and magnetic quantities, and exhibit highly non-uniform relationships: some are strongly coupled, whereas others are nearly independent. The benchmarks also vary substantially in scale, label availability, and task type, including both regression and classification objectives. Moreover, it remains unclear whether MTL methods developed primarily for vision and language can be effectively transferred to crystal property prediction while preserving its domain-specific physical structure. These unique characteristics motivate three key research questions: 
\begin{itemize}[leftmargin=2em]
    \item \textbf{RQ1 (\emph{Landscape}):} \emph{How do representative MTL paradigms perform when applied to crystal property prediction?} 
    \item \textbf{RQ2 (\emph{Paradigm Choice})}: \emph{Which paradigm provides the most favorable balance of accuracy, efficiency, and scalability?} 
    \item \textbf{RQ3 (\emph{Knowledge Injection})}: \emph{How can scientific domain knowledge be incorporated to improve multi-property prediction?}
\end{itemize}

To answer \textbf{RQ1} and \textbf{RQ2}, we systematically evaluate representative scalarization, gradient-manipulation, and MoE methods, together with the STL reference, on major benchmarks in the field (SNUMAT~\citep{kim2020band}, JARVIS-DFT~\citep{choudhary2020joint}, and Materials Project~\citep{gong2023examining}), which cover 18 properties (\Cref{sec:study}).
\textbf{Three key findings emerge.} \emph{First}, the efficiency-performance trade-off in this domain is substantial, and additional computation does not necessarily recover the performance gap. As \Cref{fig:tradeoff} shows on the accuracy-cost plane of JARVIS-DFT, every generic method remains far from the desirable lower-left corner: scalarization trains at roughly the cost of a single model but retains a large overall gap relative to STL, while gradient manipulation requires several times more computation yet may still underperform the least expensive baseline. \emph{Second}, MTL performance depends strongly on the composition of the property set. On SNUMAT, which is dominated by strongly correlated bandgap variants, simple uncertainty weighting already approaches STL performance. In contrast, JARVIS-DFT and Materials Project combine bandgaps with more weakly coupled energetic, structural, and magnetic properties. As a result, the overall gap becomes substantially larger, and the best-performing method varies across datasets. \emph{Third}, though MoE offers the most favorable balance of efficiency and scalability by addressing task interference through sparse routing, standard sparse MoE remains suboptimal and can even underperform simple scalarization methods. A key reason is that its routing is learned purely from data and does not encode scientific knowledge about which properties are physically related. This motivates the next step of our study: \textit{Can MoE routing be enhanced with scientific domain knowledge to improve multi-property prediction while preserving interpretability?}

To address \textbf{RQ3}, we exploit a distinctive advantage of the materials domain: unlike vision or NLP, where task relations are ambiguous, crystalline property prediction has \emph{a priori} task relations grounded in physics. For example, bandgaps computed under different DFT functionals probe the same electronic structure and are strongly related. We therefore analyze inter-property relationships from both physical-chemical principles and label-space Pearson correlations (\Cref{sec:EDA}). It shows that properties governed by related physical mechanisms exhibit strong statistical correlations, while properties governed by distinct physics remain weakly coupled. As a first step toward knowledge-informed MoE routing, we encode the domain knowledge through a hierarchical grouping algorithm that combines physical-chemical initialization with label-space correlation refinement. Building on this grouping, we propose \textbf{GroupMoE}, a modular architecture that partitions experts into dedicated sub-MoEs, routes each property to its corresponding group-specific sub-MoE, and complements them with shared experts. It is also \emph{plug-and-play}, integrating seamlessly into existing GNN- and transformer-based backbones such as PotNet and ComFormer~\citep{lin2023efficient, yan2024complete}. Across the three benchmarks, GroupMoE attains the lowest $\Delta m\%$ among all evaluated MTL methods (1.92, 25.60, and 35.99 on SNUMAT, JARVIS-DFT, and Materials Project, respectively). On SNUMAT it approaches single-task accuracy at about $4\times$ lower training cost, and on JARVIS-DFT it is $3.18\times$ cheaper than per-property training while roughly halving the $\Delta m\%$ of linear scalarization.
In conclusion, since GroupMoE differs only in the injected task structure, its gains directly quantify the value of scientific knowledge in MoE routing. Overall, our study provides a first empirical map of MTL for crystal multi-property prediction and points to knowledge-informed routing as a general recipe for efficient, science-aware MoE design in materials and beyond.

\begin{figure*}[t!]
\centering
\includegraphics[width=0.95\linewidth,height=148pt,keepaspectratio]{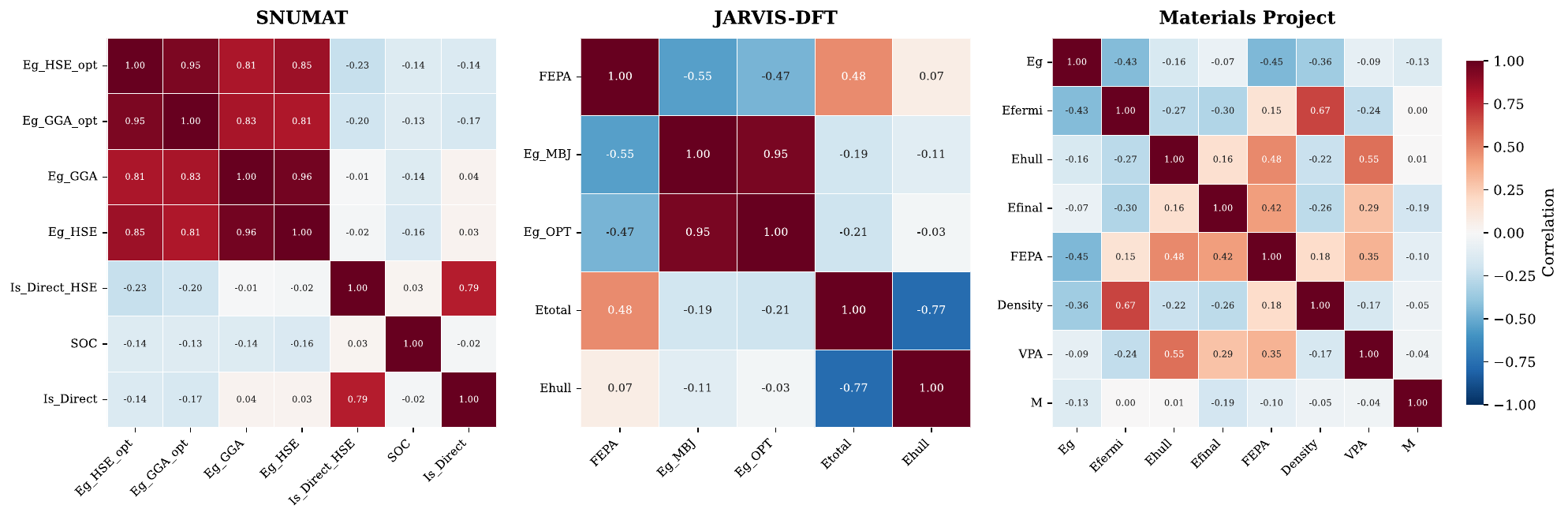}
\caption{Pearson correlation matrices revealing label-space correlation across SNUMAT (7 tasks), JARVIS-DFT (5 tasks), and Materials Project (8 tasks). Strong correlations indicate tasks suitable for shared representations and guide the task grouping; e.g., the four SNUMAT bandgap properties are strongly correlated ($\rho\geq0.81$).}
\vspace{-0.5em}
\Description{Three heatmaps of pairwise Pearson correlation coefficients between the property labels of SNUMAT (seven tasks), JARVIS-DFT (five tasks), and Materials Project (eight tasks). The four SNUMAT bandgap tasks and the two JARVIS-DFT bandgap tasks form strongly positively correlated blocks, while SOC and total magnetization are nearly uncorrelated with the other properties.}
\label{fig:task_correlations}
\end{figure*}

\section{Background and Study Design}\label{sec:setup}
We first define the object of our study: the prediction tasks and datasets (\Cref{sec:prosetup}-\ref{sec:dataset}), the MTL method families under comparison (\Cref{sec:families}), and the evaluation protocol (\Cref{sec:protocol}).

\subsection{Problem Setup and Tasks}\label{sec:prosetup}
Material property prediction has been widely studied using both physics-based and deep-learning methods. Early approaches, such as Coulomb matrices~\citep{rupp2012fast,elton2018applying}, effectively model ionic and metallic materials but struggle with generalization due to the lack of permutation invariance. Deep-learning methods provide more flexible representations~\citep{jha2018elemnet,goodall2020predicting,wang2021compositionally}, with recent work increasingly modeling crystals as 3D atomic graphs. Representative approaches include SchNet~\citep{schutt2017schnet} and CGCNN~\citep{xie2018crystal} for geometric and periodic interactions, ALIGNN~\citep{choudhary2021atomistic} for angular information, Matformer~\citep{yan2022periodic} for periodic attention, and PotNet~\citep{lin2023efficient} for physics-informed interatomic features. More recent architectures, including iComFormer, eComFormer, Crystalformer, CrystalFramer, and ReciNet~\citep{yan2024complete,taniai2024crystalformer,ito2025crystalframer,nie2025recinet}, further improve invariant, equivariant, periodic, and long-range representations. Given a crystal structure, multi-property prediction aims to simultaneously estimate a set of target properties $\mathcal{T}=\{1,\dots,T\}$ with a single model.

\subsection{Datasets}\label{sec:dataset}
We evaluate on three widely used materials science benchmarks: SNUMAT~\citep{kim2020band}, JARVIS-DFT~\citep{choudhary2020joint}, and Materials Project~\citep{gong2023examining}. Together, these datasets cover 18 distinct material properties (15 regression and 3 classification), spanning electronic, energetic, structural, and magnetic properties with labels derived from different density functional theory (DFT) settings and physical definitions. The three datasets differ substantially in scale and task composition (\Cref{tab:data_stats_overall}). Materials Project provides the most comprehensive coverage with up to 139,367 samples across 8 properties; JARVIS-DFT contributes 55,722 samples spanning 5 fundamental properties with specialized functionals; and SNUMAT provides 10,481 samples with complete annotations across 7 properties, including both bandgap values and gap-type classifications. This multi-dataset, multi-task setup presents substantial challenges due to varying data distributions and sizes, missing task labels across datasets, and the need to simultaneously optimize for both regression and classification objectives with distinct physical interpretations. 
Detailed per-property statistics, physical meanings (\Cref{tab:data_statistics}), and label correlations are provided in \Cref{fig:task_correlations}.

\begin{table}[t]
\centering
\caption{Statistics of the representative benchmark datasets in the crystalline property prediction field.}
\label{tab:data_stats_overall}
\resizebox{\columnwidth}{!}{
\begin{tabular}{l l l l l l l}
\toprule 

\multirow{2}{*}[-0.5ex]{\textbf{Dataset}} & 
\multirow{2}{*}[-0.5ex]{\textbf{Structure files}} & 
\multicolumn{4}{c}{\textbf{Structure-Description pairs}} & 
\multirow{2}{*}[-0.5ex]{\textbf{Properties}} \\
\cmidrule(lr){3-6}
& & \textbf{Total} & \textbf{Train} & \textbf{Validation} & \textbf{Test} & \\
\midrule

\textbf{SNUMAT} \cite{kim2020band} & 10,481 & 10,481 & 8,385 & 1,048 & 1,048 & 7 \\
\textbf{JARVIS-DFT}  \cite{choudhary2020joint} & 55,722 & 55,722 & 44,578 & 5,572 & 5,572 & 5 \\
\textbf{Materials Project}  \cite{jain2013commentary,gong2023examining} & 139,367 & 139,227 & 111,381 & 13,923 & 13,923 & 8 \\
\midrule 
\textbf{Total} & 205,570 & 205,430 & 164,344 & 20,543 & 20,543 & 20 \\
\bottomrule
\end{tabular}
}
\end{table}

\subsection{MTL Method Families}\label{sec:families}
We compare representative methods from the three MTL families and also benchmark single-task learning (STL) as a reference.

\textbf{STL Reference.} Single-task learning trains one independent model for each property, without sharing parameters or information across tasks. It therefore acts as a per-task oracle baseline but incurs the highest total training and storage cost, requiring $T$ separate models for $T$ properties.

\textbf{Scalarization.} Scalarization methods convert multiple task objectives into a single training objective through a weighted combination of task losses. The standard approach, linear scalarization (LS), optimizes a weighted or averaged sum of task losses \citep{caruana1997multitask}. Although efficient, LS often suffers from imbalanced training as tasks converge at different rates. To alleviate this issue, \citet{kendall2018multi} weight individual loss functions based on homoscedastic uncertainties, while \citet{liu2019end} adjust weights based on the relative rate of loss descent to better synchronize task optimization. These methods are simple to implement and introduce essentially no computational overhead beyond training a single shared model.

\begin{figure*}[t]
    \centering
    \includegraphics[width=.92\linewidth]{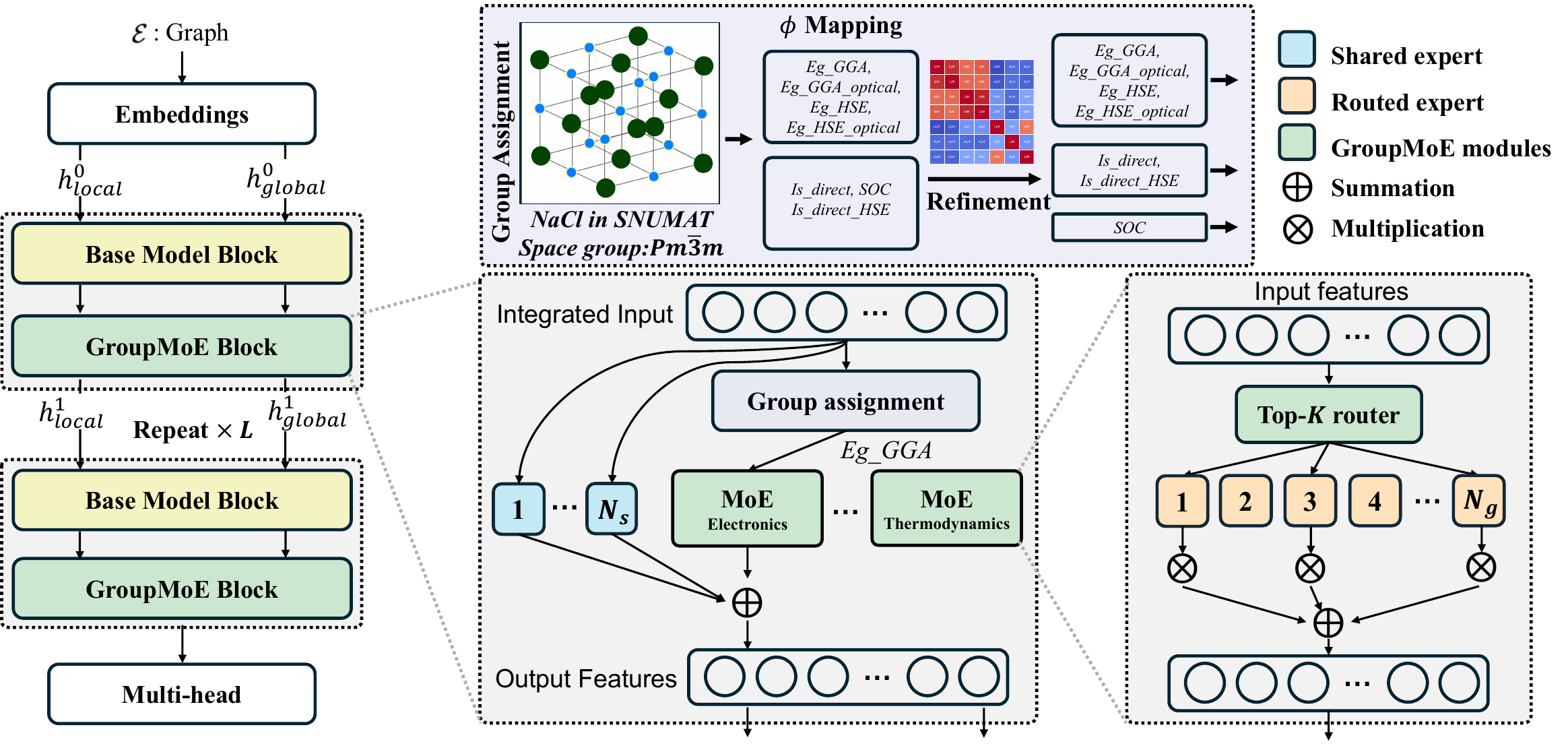}
    \caption{GroupMoE Architecture. \textbf{(Left)} Model architecture with alternating base model blocks, such as PotNet, ComFormer, or ReciNet, and GroupMoE blocks. \textbf{(Top)} 7-task grouping example for NaCl in the SNUMAT dataset. \textbf{(Center)} Group-specific MoE with shared experts. \textbf{(Right)} Top-$K$ routing combining expert outputs via weighted aggregation. Overall, properties are routed to group-specific MoEs based on group assignment, enabling specialized knowledge while maintaining shared representations.}
    \Description{Diagram of the GroupMoE architecture. Base model blocks alternate with GroupMoE blocks. Each property is sent, according to its group assignment, to a group-specific mixture-of-experts module with top-K routing, whose output is added to the averaged output of always-active shared experts. An example shows the seven SNUMAT tasks divided into three groups.}
    \label{fig:groupmoe_arch}
    \vspace{-0.5em}
\end{figure*}

\textbf{Gradient Manipulation.} Another line of work formulates MTL as multi-objective optimization and employs the Multi-Gradient Descent Algorithm (MGDA) to mitigate gradient conflict \citep{desideri2012multiple, sener2018multi}. For example, CAGrad \citep{liu2021conflict} constrains the update direction, while PCGrad \citep{yu2020gradient} resolves conflicts by projecting gradients onto the normal plane. Nash-MTL \citep{navon2022multi} considers the gradient combination step as a bargaining game. SDMGrad \citep{xiao2023direction} precisely controls the gradient conflict in each epoch with a direction-oriented mechanism, and FairGrad \citep{ban2024fair} incorporates $\alpha$-fairness. However, they require computing all $T$ task gradients at every training step, leading to substantial computational and memory overhead as the number of properties increases.

\textbf{MoE-based.} Mixture-of-Experts (MoE) has recently emerged as a flexible architectural approach to multi-task learning, where different inputs or tasks can activate different subsets of model parameters, reducing task interference. Sparse MoE \citep{shazeer2017outrageously} follows this architectural paradigm. 
More recently, MoE has been adopted for MTL model design: M$^3$ViT \citep{fan2022m3vit} sparsely activates task-specific experts during training to avoid conflicts between tasks, and Mod-Squad \citep{chen2023mod} lets experts be both cooperative and specialized through a mutual-information loss. A MoE layer consists of a set of expert networks $E_i, \forall i\in[1,N]$, and a routing network that selects a subset of experts for each input. Experts are typically implemented as multi-layer perceptrons \citep{fedus2022switch}. We adopt the widely used top-$K$ routing strategy, where the MoE output for an input $x$ is a weighted sum over the $K$ selected experts:
\begin{align}\label{eq:moe}
&q=\sum_{i=1}^N\mathcal{R}_i(x)E_i(x),\nonumber\\
&\text{s.t. }\mathcal{R}(x)=\text{TopK}(\text{Softmax}(xW+\mathcal{N}(0,1)\text{Softplus}(xW_\text{noise}))),
\end{align}
where $W$ and $W_{\text{noise}}$ are router parameters, $\mathcal{N}(0,1)$ denotes standard Gaussian noise, and the TopK($\cdot$) operator retains only the $K$ largest routing weights and sets the rest to zero. Routing activates only a small number of experts per input, which mitigates gradient conflict and avoids computing per-task gradients.

\subsection{Evaluation Protocol}\label{sec:protocol}
\textbf{Backbones.} Crystal property prediction backbones broadly follow two architectures: graph neural networks (GNNs) and graph transformers. We include representative models from both families. For the main experiments, we select ReciNet~\citep{nie2025recinet}, a recent competitive architecture that models long-range interactions through reciprocal-space representations, as the shared backbone for all MTL methods to ensure a controlled comparison. To study the effect of base-model capacity and verify backbone-agnostic conclusions, we additionally consider SchNet, CGCNN, Matformer, PotNet, and eComFormer \citep{schutt2017schnet, xie2018crystal, yan2022periodic, lin2023efficient, yan2024complete} in \Cref{sec:main-results}.

\noindent\textbf{Metrics.} For regression tasks, we use the test Mean Absolute Error (MAE). For classification tasks, the label distribution is imbalanced (e.g., only 1.2\% of SNUMAT materials are positive for spin-orbit coupling); we therefore use the balanced accuracy score (BAcc)~\citep{brodersen2010balanced}, which averages recall across classes. To quantify overall multi-task performance, we report $\bf\Delta m\%$, the average relative performance drop of a multi-task model against its single-task counterpart \citep{maninis2019attentive}:
$\Delta m \% = \frac{1}{T}\sum_{t=1}^T(-1)^{\delta_t}(M_{m,t}-M_{b,t})/M_{b,t} \times 100,$
where $M_{m,t}$ and $M_{b,t}$ denote the performance of the $t$-th task under the multi-task model $m$ and the single-task model $b$, respectively, and $\delta_t=1$ if higher values are better for task $t$ and $0$ otherwise. Lower $\Delta m\%$ is better, and $\Delta m\%>0$ indicates an overall gap to STL.
We additionally report the mean rank (MR)~\citep{navon2022multi}, the rank of a method among all compared MTL methods; lower MR is better. Hyperparameter settings are summarized in \Cref{app:exp-details}.

\begin{table*}[t!]
\centering
\caption{Performance comparison on the SNUMAT dataset. Regression tasks are evaluated using the test MAE, while classification tasks are evaluated using balanced accuracy. $\Delta m\%$ evaluates the overall performance, and MR is the mean rank across tasks among the eight MTL methods (STL excluded; ties share the average rank). GroupMoE is introduced in \Cref{sec:method}.}
\label{tab:snumat_results}
\resizebox{\textwidth}{!}{
\begin{tabular}{lccccccccc}
\toprule
\multirow{3}{*}{\textbf{Methods}} & \multicolumn{4}{c}{\textbf{Regression tasks}} & \multicolumn{3}{c}{\textbf{Classification tasks}} & &\\
\cmidrule(lr){2-5}
\cmidrule(lr){6-8}
&\textbf{HSE Optical$\downarrow$} & \textbf{GGA Optical$\downarrow$} & \textbf{Bandgap GGA$\downarrow$} & \textbf{Bandgap HSE$\downarrow$} & \textbf{Is Direct HSE$\uparrow$} & \textbf{SOC$\uparrow$}  & \textbf{Is Direct$\uparrow$}&\multirow{2}{*}{$\Delta m\%\downarrow$}&\multirow{2}{*}{$\mathrm{MR}\downarrow$}\\
& eV & eV & eV & eV &  &  &  & &\\
\midrule
STL & 0.553 & 0.511 & 0.312 & 0.351 & 0.669 & 0.823 & 0.694 & & \\
\midrule
LS & 0.585 & 0.533 & 0.332 & 0.384  & 0.666 & 0.804 & \textbf{0.686} & 4.26 & 3.00 \\
UW & 0.578 & 0.529 & 0.324 & 0.379  & 0.654 & 0.830 & 0.671 & 3.51 & 2.86 \\
\midrule
MGDA & 0.735 & 0.777 & 0.474 & 0.644  & 0.582 & 0.748 & 0.565 & 37.30 & 8.00 \\
CAGrad & 0.660 & 0.587 & 0.380 & 0.604 & 0.652 & 0.776 & 0.677 & 19.83 & 6.21 \\
PCGrad & 0.602 & 0.584 & 0.361 & 0.409 & 0.652 & 0.812 & 0.655 & 9.27 & 5.64 \\
SDMGrad & 0.590 & 0.572 & 0.354 & 0.403 & 0.651 & 0.750 & 0.653 & 9.20 & 5.86 \\
\midrule
Sparse MoE & 0.587 & 0.536 & 0.340 & 0.400  & \textbf{0.668} & \textbf{0.831} & 0.684 & 4.94 & 2.93 \\
\rowcolor{groupgray}
GroupMoE (\textbf{ours}) & \textbf{0.575} & \textbf{0.518} & \textbf{0.313} & \textbf{0.373} & 0.667 & \textbf{0.831} & 0.679 & \colorbox[RGB]{204, 229, 255}{\textbf{1.92}} & \textbf{1.50} \\
\bottomrule
\end{tabular}
}
\end{table*}

\begin{table}[t!]
\centering
\caption{Performance comparison on the JARVIS-DFT dataset. Regression tasks are evaluated using the test MAE. MR is the mean rank among the eight MTL methods.}
\label{tab:jarvis_results}
\resizebox{\columnwidth}{!}{
\begin{tabular}{lccccccc}
\toprule
\multirow{2}{*}{\textbf{Methods}}
& \textbf{FEPA}$\downarrow$
& \textbf{Bandgap (MBJ)}$\downarrow$
& \textbf{Bandgap (OPT)}$\downarrow$
& \textbf{Etotal}$\downarrow$
& \textbf{Ehull}$\downarrow$
& \multirow{2}{*}{$\Delta m\%$$\downarrow$}
& \multirow{2}{*}{$\mathrm{MR}\downarrow$} \\
\cmidrule(lr){2-6}
& eV/atom & eV & eV & eV/atom & eV & & \\
\midrule
STL & 0.027 & 0.239 & 0.126 & 0.027 & 0.048 & & \\
\midrule
LS & 0.049 & 0.240 & 0.136 & 0.053 & 0.092 & 55.56 & 7.20 \\
UW & 0.044 & 0.219 & 0.113 & 0.052 & 0.084 & 42.98 & 4.40 \\
\midrule
MGDA & 0.039 & 0.215 & 0.118 & 0.049 & 0.081 & 35.66 & 3.20 \\
CAGrad & 0.046 & \textbf{0.212} & 0.115 & 0.077 & 0.086 & 62.87 & 5.20 \\
PCGrad & 0.038 & 0.217 & 0.122 & 0.059 & 0.074 & 40.21 & 4.40 \\
SDMGrad & 0.040 & 0.225 & 0.125 & 0.057 & 0.083 & 45.10 & 5.80 \\
\midrule
Sparse MoE & 0.037 & 0.227 & 0.119 & 0.054 & 0.082 & 39.45 & 4.60 \\
\rowcolor{groupgray}
GroupMoE (\textbf{ours}) & \textbf{0.034} & 0.213 & \textbf{0.112} & \textbf{0.047} & \textbf{0.072} & \colorbox[RGB]{204, 229, 255}{\textbf{25.60}} & \textbf{1.20} \\
\bottomrule
\end{tabular}
}
\vspace{-0.7em}
\end{table}

\section{A Systematic Study of MTL Methods on  Multi-Property Prediction}\label{sec:study}
We now answer \textbf{RQ1} and \textbf{RQ2}: how do representative MTL methods behave on crystal multi-property prediction, and which paradigm is best suited to the domain?

\subsection{Overall Results}\label{sec:overall}
\Cref{tab:snumat_results,tab:jarvis_results} report the results on SNUMAT and JARVIS-DFT, and \Cref{tab:mp_results} in the appendix reports Materials Project. For completeness, the tables include our GroupMoE (introduced in \Cref{sec:method}), while this section focuses on the generic MTL methods. On \textit{SNUMAT}, scalarization-based methods perform strongly, with UW and LS achieving $\Delta m\%$ values of 3.51 and 4.26, respectively. In contrast, all four gradient-manipulation methods yield larger gaps (SDMGrad 9.20, PCGrad 9.27, CAGrad 19.83, and MGDA 37.30), suggesting that explicit gradient manipulation does not necessarily improve multi-property prediction in this setting. \textit{JARVIS-DFT} is considerably more challenging, as all generic methods exhibit larger overall gaps. MGDA performs best with a $\Delta m\%$ of 35.66, followed by sparse MoE (39.45), PCGrad (40.21), UW (42.98), and SDMGrad (45.10), whereas LS and CAGrad reach 55.56 and 62.87, respectively. Nevertheless, several methods outperform STL on strongly coupled properties. For example, CAGrad reduces the MBJ bandgap MAE from 0.239 to 0.212, demonstrating the potential for positive transfer. On \textit{Materials Project}, UW achieves the best generic MTL result with a $\Delta m\%$ of 36.87. LS, CAGrad, and MGDA obtain comparable values of 42.08, 43.75, and 44.50, while sparse MoE performs worst at 48.51.

\subsection{Observations}\label{sec:observations}
\noindent\textbf{Observation 1 (Efficiency-performance trade-off).} \emph{Existing MTL methods exhibit an unfavorable trade-off between predictive performance and training efficiency.} As shown in \Cref{fig:tradeoff}, scalarization methods operate near the cost of a single backbone but retain large performance gaps, with LS yielding $\Delta m\%=55.56$ on JARVIS-DFT. Gradient-manipulation methods increase per-epoch training cost to $2.46$--$4.49\times$ across all datasets due to per-task gradient computation, without reliably achieving better performance. In contrast, separate STL models attain $\Delta m\%=0$ by definition but incur the highest cost ($5\times$ for JARVIS-DFT). These results show that existing approaches do not achieve favorable scaling between computational cost and predictive performance.

\noindent\textbf{Observation 2 (No generic method is consistently good).} \emph{The best generic baseline changes from dataset to dataset, and the expensive methods are the least reliable.} UW is the strongest generic method on SNUMAT (3.51) and Materials Project (36.87) but falls behind on JARVIS-DFT (42.98). MGDA is the strongest generic method on JARVIS-DFT (35.66) yet the worst on SNUMAT (37.30); CAGrad spans 19.83 (SNUMAT) to 62.87 (JARVIS-DFT); PCGrad and SDMGrad are never the best (9.27/9.20 on SNUMAT, 40.21/45.10 on JARVIS-DFT). This volatility is problematic: a practitioner cannot know in advance which generic method will work on a new materials dataset, and the methods with the highest compute budgets are precisely the most volatile.

\noindent\textbf{Observation 3 (MoE is prevailing, but vanilla MoE underperforms).} \emph{Architecturally, MoE offers scalability for growing properties; empirically, task-agnostic routing fails.} Unlike gradient-manipulation methods, MoE mitigates task interference through input-dependent routing over a sparse subset of experts, avoiding explicit per-task gradient computation while providing conditional model capacity and modular scalability. Yet vanilla sparse MoE is suboptimal across datasets, 4.94 on SNUMAT (behind UW and LS), 39.45 on JARVIS-DFT, and 48.51 on Materials Project. The potential reason is that its routing is purely data-driven: experts are not aligned with any meaningful tasks. Material properties span heterogeneous physical categories with non-uniform inter-task relationships, so unconstrained routing may fail to extract physically meaningful features, leading to limited interpretability and suboptimal performance.

\takeaway{Generic MTL methods remain either inaccurate or expensive: LS shows high error rates, while gradient manipulation introduces substantial computational overhead without consistent performance gains.}

\takeaway{Sparse MoE offers a scalable alternative, but task-agnostic routing remains suboptimal. This motivates incorporating scientifically grounded inter-property relationships into expert routing.}

\section{Injecting Domain Knowledge into MoE}\label{sec:method}
Building on these takeaways, we take a step further and investigate how to push the efficiency-performance boundary by improving MoE routing, answering \textbf{RQ3}. Since task-agnostic routing does not account for the property relationships, we first study the physical and statistical inter-property relationships present in the data (\Cref{sec:EDA}). We then formalize this process through a hierarchical grouping algorithm (\Cref{sec:rule}) and incorporate the resulting task groups into MoE routing (\Cref{sec:arch}).

\subsection{Property Relationship Analysis}\label{sec:EDA}
In multi-task learning, identifying task relationships is crucial for leveraging positive transfer and minimizing negative transfer. Unlike vision or NLP, where task relations are often ambiguous or purely empirical, material properties are governed by the atomic arrangement, and understanding their relationships before training is both possible and essential. We therefore analyze task relationships from two complementary perspectives: \emph{physical-chemical principles} and \emph{statistical label-space correlation}. For the latter, we compute pairwise Pearson correlation coefficients between training labels within each dataset 
\begin{align}\label{eq:pc}
\rho_{ij} = \frac{\sum_{s=1}^{S}(y_i^s - \bar{y}_i)(y_j^s - \bar{y}_j)}{\sqrt{\sum_{s=1}^{S}(y_i^s - \bar{y}_i)^2}\sqrt{\sum_{s=1}^S(y_j^s - \bar{y}_j)^2}},
\end{align}
where $y_i^s/y_j^s$ denotes the label of property $i/j$ for sample $s$ and $\bar{y}_i=\frac{1}{S}\sum_{s=1}^Sy_i^s$. 
The resulting matrices are visualized in \Cref{fig:task_correlations}.

\textbf{SNUMAT.}
SNUMAT contains electronic bandgap properties computed under different DFT approximations and physical definitions, leading to hierarchical task relationships. Electronic bandgaps computed with GGA and HSE describe the same physical quantity but differ in their treatment of electron-electron interactions. The distinction between electronic and optical gaps mainly arises from momentum conservation~\citep{peter2010fundamentals}. Bandgap type (direct vs.\ indirect) is determined by band-structure topology and is generally consistent across functionals~\citep{setyawan2010high}. In contrast, spin-orbit coupling (SOC) originates from relativistic interactions that scale primarily with atomic number~\citep{koelling1977technique}, and is therefore governed by different physics than the bandgap. The label-space correlations strongly reflect this underlying physical structure. The same gap (electronic or optical) computed with GGA and HSE shows extremely high correlation ($\rho\geq0.95$), indicating that functional choice mainly affects scale, not ranking. Overall, the four regression tasks form a tightly connected cluster ($\rho\geq0.81$), while direct/indirect classification shows strong agreement across GGA and HSE ($\rho=0.79$), reflecting consistent band topology. SOC exhibits near-zero correlation with others ($|\rho| \leq 0.16$), confirming its statistical independence.

\textbf{JARVIS-DFT.}
The five properties in JARVIS-DFT reflect diverse physical origins spanning electronic structure and thermodynamic stability. Formation energy and bandgaps are often anti-correlated: stable materials (with large negative formation energy) tend to have narrow bandgaps \citep{curtarolo2013high}. MBJ and OPT bandgaps, despite using different DFT functionals, aim to approximate the same Kohn-Sham energy gap~\citep{tran2009accurate}. Total energy and Ehull are inherently linked through the thermodynamic convex hull: materials with low total energy are more likely to be close to the hull and thus more stable~\citep{sun2016thermodynamic}. The label-space correlations support these physical insights. MBJ and OPT bandgaps are strongly correlated ($\rho = 0.95$). Total energy and Ehull are negatively correlated ($\rho = -0.77$): as expected, low-energy materials tend to be more stable and close to the convex hull. Formation energy and Ehull, however, show weak correlation ($\rho = 0.07$), since Ehull reflects phase-level competition beyond intrinsic stability. Similarly, bandgaps have negligible correlation with Ehull ($\rho \approx -0.1$), reinforcing that electronic structure and thermodynamic competitiveness are largely decoupled.

\textbf{Materials Project.}
This dataset spans electronic, thermodynamic, structural, and magnetic domains, forming a rich multi-physics prediction landscape. Similarly, bandgap and formation energy per atom (FEPA) exhibit an inverse relationship. Fermi energy (Efermi), reflecting the electrochemical potential of electrons, correlates with atomic packing. Dense materials exhibit higher Fermi levels due to Pauli exclusion, raising the highest occupied states~\citep{ashcroft1976solid}. Thermodynamic quantities, including FEPA, Efinal, and Ehull, form a conceptually related triad~\citep{jain2013commentary}. Finally, total magnetization arises from unpaired electron spins and is highly specific to certain material classes. The correlation structure reinforces physically grounded groupings. Efermi and density show the strongest correlation ($\rho = 0.67$), consistent with atomic packing driving the electron chemical potential. Bandgap is moderately anti-correlated with formation energy ($\rho = -0.45$), Fermi energy ($\rho = -0.43$), and density ($\rho = -0.36$), reflecting the thermodynamic-electronic tradeoff where stability and dense packing favor narrow gaps. FEPA correlates moderately with both Efinal ($\rho = 0.42$) and Ehull ($\rho = 0.48$), given their shared computational origin and stability implications. Notably, Ehull correlates with volume per atom ($\rho = 0.55$), indicating that metastable materials often feature looser atomic packing. Total magnetization remains largely independent ($|\rho| < 0.2$).

\takeaway{Properties governed by related physical mechanisms exhibit stronger label-space correlations, while physically distinct properties remain weakly coupled. Moreover, the correlation patterns vary across datasets, necessitating consideration of dataset-specific statistical structure.}

\subsection{Grouping Motivation and Algorithm}\label{sec:rule}
To better leverage inter-property relationships, we propose a hierarchical grouping strategy that identifies task structure before model training.
Most prior MTL and MoE studies focus on domains such as vision or language, where task relationships are often ambiguous or purely empirical \citep{liu2021conflict,chen2023mod,jeong2025selective}. To estimate task relationships, some methods rely on gradient-based measures, but computing $T$ gradients per step introduces substantial overhead \citep{li2024scalable}. Others require training a full model before measuring task similarity, which is impractical for large-scale applications \citep{fifty2021efficiently}. In contrast, \Cref{sec:EDA} shows that crystalline property prediction is inherently more structured: task grouping information can be determined from domain knowledge and label correlation analysis alone, before training.

Therefore, we propose a \emph{hierarchical grouping algorithm} (\Cref{alg:grouping}) that automatically constructs the task partition by coupling a domain-knowledge prior with data-driven statistical refinement. Formally, the algorithm realizes a mapping
$\mathcal{A}:(\phi,\{y_t\}_{t\in\mathcal{T}},\bar{\tau},\underline{\tau})\mapsto(\Pi,\mathcal{U})$
that, for any task set $\mathcal{T}=\{1,\dots,T\}$, returns a partition $\Pi=\{\mathcal{G}_1,\dots,\mathcal{G}_K\}$ together with an ungrouped set $\mathcal{U}\subseteq\mathcal{T}$, where $K$ is the number of groups and each member of $\mathcal{U}$ forms its own singleton group. Its two stages operate at different levels of the knowledge hierarchy: Stage~I instantiates a coarse partition from the standard physical-chemical taxonomy of material properties, and Stage~II refines this partition against the empirical evidence carried by the training labels. The algorithm is \emph{dataset-agnostic and training-free}: its only inputs are the category prior $\phi$ and the training labels. Applying it to a new dataset is therefore fully mechanical, and the group assignment is determined by \Cref{alg:grouping} rather than chosen by hand.
\begin{algorithm}[t]
\caption{Hierarchical Grouping}
\label{alg:grouping}
\begin{algorithmic}[1]
\REQUIRE Tasks $\mathcal{T}=\{1,\dots,T\}$, training labels $\{y_t\}_{t\in\mathcal{T}}$, category map $\phi:\mathcal{T}\!\to\!\mathcal{C}$, thresholds $\bar{\tau}$ and $\underline{\tau}$
\ENSURE Partition $\Pi$ and ungrouped set $\mathcal{U}$
\STATE Initialize partition by physical-chemical prior:
       $\Pi_0\leftarrow\{\,\mathcal{G}_c=\{t\in\mathcal{T}\mid \phi(t)=c\}\mid c\in\mathcal{C}\,\}$
\STATE Compute pairwise masked Pearson correlations $\rho_{tj}$ from training labels via \cref{eq:pc}
\STATE Construct statistical affinity matrix $A_{tj}\leftarrow|\rho_{tj}|$
\STATE Initialize $\Pi\leftarrow\Pi_0$, $\mathcal{U}\leftarrow\varnothing$
\FOR{each task $t\in\mathcal{T}$}
    \STATE Let $\mathcal{G}_c$ denote the current group of $t$ in $\Pi$
    \STATE Compute in-group support $a_{\mathrm{in}}(t)=\max_{j\in\mathcal{G}_c\setminus\{t\}}A_{tj}$
    \STATE Compute out-of-group support $a_{\mathrm{out}}(t)=\max_{j\notin\mathcal{G}_c}A_{tj}$
    \IF{$a_{\mathrm{in}}(t)\geq\bar{\tau}$}
        \STATE Keep $t$ in $\mathcal{G}_c$
    \ELSIF{$a_{\mathrm{out}}(t)\geq\underline{\tau}$}
        \STATE Reassign $t$ to the group containing $\arg\max_{j\notin\mathcal{G}_c}A_{tj}$
    \ELSE
        \STATE Mark $t$ as ungrouped: $\mathcal{U}\leftarrow\mathcal{U}\cup\{t\}$ and remove $t$ from $\Pi$
    \ENDIF
\ENDFOR
\RETURN Partition $\Pi$ and ungrouped set $\mathcal{U}$
\vspace{-0.5em}
\end{algorithmic}
\end{algorithm}

\textbf{Stage I: Physical-Chemical Initialization.} The algorithm begins by categorizing properties based on their underlying physical-chemical principles and types. Let $\phi:\mathcal{T}\!\to\!\mathcal{C}$ map each task to its property category, inducing the initial partition $\Pi_0=\{\mathcal{G}_c\mid c\in\mathcal{C}\}$ with $\mathcal{G}_c=\{t\in\mathcal{T}\mid\phi(t)=c\}$. For crystalline property prediction, $\phi$ is initialized as (i) \emph{electronic}, including band gaps computed via different DFT functionals (Eg\_MBJ, Eg\_OPT, Eg\_GGA, Eg\_HSE); (ii) \emph{thermodynamic}, such as formation energy (FEPA), total energy (Etotal), and energy above hull (Ehull); (iii) \emph{structural}, including density and VPA; and (iv) \emph{magnetic}, such as total magnetization (M). Tasks within the same category probe related aspects of the electronic or atomic structure and are expected to benefit from shared representations. Crucially, $\phi$ depends only on universally defined property semantics in materials science, and is therefore reusable across datasets.

\textbf{Stage II: Label-Space Correlation Refinement.} Knowledge priors alone can miss dataset-specific statistical interactions, so the second stage refines $\Pi_0$ against the training labels. The algorithm constructs the statistical affinity matrix $A\in[0,1]^{T\times T}$ with $A_{tj}=|\rho_{tj}|$, where $\rho_{tj}$ follows \cref{eq:pc} and is estimated under pairwise non-missing label masks. For each task $t\in\mathcal{G}_c\in\Pi_0$, it measures the strongest in-group and out-of-group affinities,
\begin{equation}
a_{\text{in}}(t) \;=\; \max_{j\in\mathcal{G}_c\setminus\{t\}} A_{tj},
\qquad
a_{\text{out}}(t) \;=\; \max_{j\notin\mathcal{G}_c} A_{tj},
\label{eq:affinity}
\end{equation}
and applies a dual-threshold reassignment rule: $t$ stays in $\mathcal{G}_c$ if $a_{\text{in}}(t)\!\geq\!\bar{\tau}$; otherwise, when $a_{\text{out}}(t)\!\geq\!\underline{\tau}$, $t$ migrates to the group containing its strongest out-of-group partner $\arg\max_{j\notin\mathcal{G}_c}A_{tj}$; $t$ joins $\mathcal{U}$ when neither condition holds. Reassignment thus requires both weak in-group support and a clearly stronger out-of-group alternative. Rather than tuning $\bar{\tau}$ and $\underline{\tau}$ as opaque hyperparameters, we treat them as interpretable cutoffs on correlation magnitude and reuse $\bar{\tau}=0.5$ and $\underline{\tau}=0.4$ across all three benchmarks despite their different levels of correlation.

Beyond being training-free, \Cref{alg:grouping} is efficient and fully determined by its inputs with an $O(T^2S)$ correlation estimation over $S$ training samples. The refinement is a single pass over tasks, so the partition for even the largest benchmark is produced in seconds, before any model training begins. The resulting assignments are summarized in \Cref{tab:groupingassignment}. 
We also validate the algorithm empirically: the ablation in \Cref{sec:ablation} shows that each stage contributes to final accuracy, and the sensitivity analysis in \Cref{tab:threshold} shows that performance is robust over a reasonable threshold interval.

\subsection{Model Architecture}\label{sec:arch}

To effectively leverage the grouping information obtained by \Cref{alg:grouping}, we further propose \textbf{GroupMoE}, which explicitly incorporates the task grouping into the MoE architecture by constraining each property's routing to a group-specific sub-MoE (e.g., electronic or thermodynamic). The overall structure is illustrated in \Cref{fig:groupmoe_arch} and consists of the following components.

\textbf{Base Model with Plug-and-Play GroupMoE Blocks.}
Existing approaches for material property prediction predominantly adopt message-passing architectures, including both GNN-based and transformer-based models, to capture short- and long-range interactions across atomic structures, such as PotNet or ComFormer \citep{lin2023efficient, yan2024complete, nie2025recinet, ito2025crystalframer}. However, these models typically do not support multi-property prediction or incorporate MoE mechanisms. To address this limitation, we introduce a modular GroupMoE block that can be seamlessly integrated into existing message-passing pipelines in a plug-and-play manner. Suppose the output of the base model block at the $l$-th layer for task $t$ with input feature $h_t^l$ is denoted as $z_t^l=\text{BaseModelBlock}(h_t^l),$ where $h_t^l=(h_{\text{local},t}^l,h_{\text{global},t}^l)$ represents the concatenated local and global input features. The GroupMoE block is inserted after each message-passing layer and operates on the intermediate representations $z_t^l$. After $L$ rounds of message passing, a multi-head decoder outputs task-specific property predictions used for computing the final loss.

\textbf{GroupMoE Block.} Given the intermediate structural representations $z_t^l$ from the base model block, we process each task individually through the GroupMoE block. Specifically, each task is first assigned to the group-specific MoE module (e.g., electronics or thermodynamics) according to the group assignment determined in \Cref{sec:rule}. The task's representations $z_t^l$ are then passed to the chosen MoE module and to the shared experts that are shared across all MoE modules. Each MoE module inherits the standard sparse MoE structure \citep{shazeer2017outrageously}, and the final output $h^{l+1}_t$ of the $l$-th message-passing layer for task $t$ is
\begin{align}
&h^{l+1}_t = \underbrace{\sum_{i=1}^{N_g}\mathcal{R}^g_i(z_t^l)E_i^g(z_t^l)}_{\text{group-specific experts}} +
\underbrace{\frac{1}{N_s}\sum_{j=1}^{N_s} E_{j}^s(z_t^l)}_{\text{shared experts}},
\end{align}
where $N_g$ denotes the number of group-specific experts, $\mathcal{R}^g$ denotes the same routing network with the Top$K(\cdot)$ operator as in \cref{eq:moe} for a specific group $g$, $E_i^g$ denotes a group-specific expert, $N_s$ denotes the number of shared experts, and $E_j^s$ represents the $j$-th shared expert network. Importantly, the shared experts $E_j^s, \forall j \in [N_s]$, are always activated and are designed to capture generalizable features that benefit all task groups, promoting positive transfer and serving as a consistent representational backbone \citep{tang2020progressive,liu2024deepseek}. In contrast, the group-specific experts focus on specialized signals tailored to the properties within each group. Currently, the outputs of shared and group-specific experts are combined with equal weight, as the primary focus is on the effect of task grouping. As a potential extension, one could introduce a learnable weighting scheme to dynamically adjust their relative contributions per property. Lastly, this architecture recovers the sparse MoE by removing shared experts ($N_s=0$) and allocating all tasks to a single group: GroupMoE is thus a strict generalization of the sparse MoE baseline studied in \Cref{sec:study}, and the difference between the two isolates precisely the effect of the injected domain knowledge.

\section{Experimental Analysis of GroupMoE}\label{sec:analysis}
In the context of \textbf{RQ3}, we comprehensively evaluate GroupMoE in terms of predictive performance, backbone generalization, training efficiency, and expert specialization (\Cref{sec:main-results}), compare it with separate STL models under a matched training budget (\Cref{sec:budget}), and conduct design ablations on hierarchical grouping, shared experts, and grouping thresholds (\Cref{sec:ablation}).

\subsection{Does Knowledge-Informed Routing Work?}\label{sec:main-results}
\textbf{Main Results.} \Cref{tab:snumat_results,tab:jarvis_results} (and \Cref{tab:mp_results} in the appendix) show that GroupMoE achieves the lowest $\Delta m\%$ on all three datasets: 1.92 on SNUMAT, 25.60 on JARVIS-DFT, and 35.99 on Materials Project. The most controlled comparison is against sparse MoE, which shares the architecture family and differs only in the absence of grouped routing and shared experts: GroupMoE improves $\Delta m\%$ from 4.94 to 1.92 on SNUMAT, from 39.45 to 25.60 on JARVIS-DFT, and from 48.51 to 35.99 on Materials Project, turning the weakest method in the study into the strongest. GroupMoE also outperforms the best generic baseline on each dataset: UW on SNUMAT (3.51) and Materials Project (36.87), and MGDA on JARVIS-DFT (35.66).
The advantage also holds under mean rank over MTL methods.

\noindent\textbf{Generalization across Backbones.} We examine backbone dependence from two complementary views. \emph{First, varying the backbone under a fixed method} (\Cref{tab:plug-and-play}): performance varies based on the underlying model capacity. SchNet and CGCNN only capture short-range interactions, showing relatively high $\Delta m\%$ values (e.g., 15.22 and 11.83 on SNUMAT, respectively). In contrast, PotNet and eComFormer benefit from long-range interaction modeling and achieve lower $\Delta m\%$ (e.g., 47.73 and 35.05 on JARVIS-DFT). ReciNet achieves the best performance, due to the use of reciprocal-space information. \emph{Second, varying the method under a fixed backbone} (\Cref{tab:jarvis_results2}): with eComFormer as the backbone on JARVIS-DFT, GroupMoE again attains the lowest $\Delta m\%$ (35.05), outperforming UW (42.71), MGDA (42.85), CAGrad (45.17), and LS (51.82). 

\noindent\textbf{Training Efficiency.} GroupMoE achieves a favorable efficiency-performance trade-off (Figure~\ref{fig:training-time}). It is over 3$\times$ faster than training separate models per property and
1.5$\times$ faster than gradient manipulation methods, while incurring only 1.6–2.2$\times$ overhead compared to single-task learning.

\noindent\textbf{Expert Specialization.} We visualize the learned embeddings using t-SNE across all tasks for three datasets, which form distinct clusters aligned with hierarchical grouping (\Cref{fig:tsne_combined}). This visualization confirms that GroupMoE produces clearly separated task embeddings in representation space.

\takeaway{GroupMoE pushes the efficiency-performance frontier by achieving the best overall accuracy among MTL methods while remaining substantially more efficient than separate per-property training as shown in \Cref{fig:tradeoff}.}

\takeaway{The proposed routing design is plug-and-play across both short-range and long-range material representation backbones, including GNN- and transformer-based architectures.}

\begin{figure}[t]
\centering
\includegraphics[width=1\columnwidth]{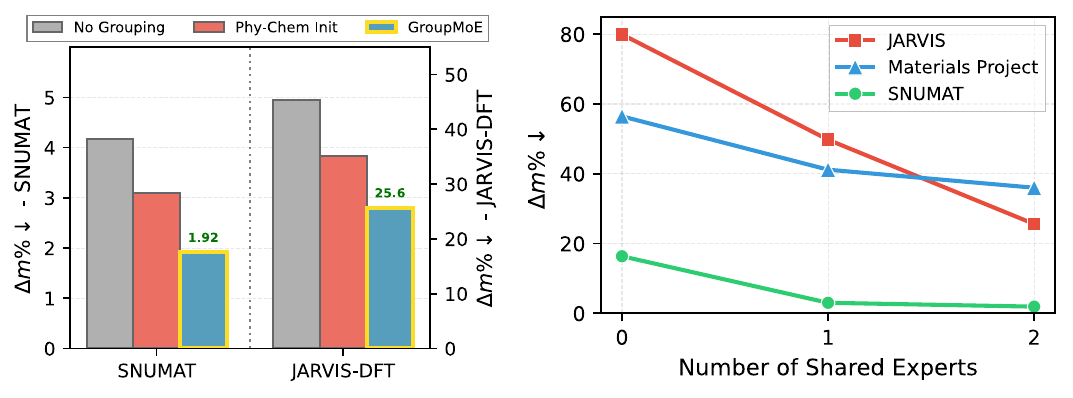}
\caption{Ablation study on grouping strategies (left) and the shared experts (right). Lower $\Delta m\%$ is better.}
\Description{Two panels. Left: bar chart of Delta m percent without grouping, with physical-chemical initialization only, and with full hierarchical grouping, decreasing from about 4.2 to 3.1 to 1.92 on SNUMAT and from about 45 to 35 to 25.6 on JARVIS-DFT. Right: line chart of Delta m percent against the number of shared experts (zero, one, two) for JARVIS-DFT, Materials Project, and SNUMAT, decreasing on all three datasets as shared experts are added.}
\label{fig:ablation}
\end{figure}

\begin{table}[t!]
\centering
\caption{GroupMoE as a plug-and-play module measuring $\Delta m\%$ across base models.}
\label{tab:plug-and-play}
\resizebox{\columnwidth}{!}{
\begin{tabular}{lcccccc}
\toprule
\textbf{Dataset} & \textbf{SchNet}~\citep{schutt2017schnet} & \textbf{CGCNN}~\citep{xie2018crystal} & \textbf{Matformer}~\citep{yan2022periodic} & \textbf{PotNet}~\citep{lin2023efficient} & \textbf{eComFormer}~\citep{yan2024complete} & \textbf{ReciNet}~\citep{nie2025recinet} \\
\midrule
SNUMAT & 15.22 & 11.83 & 8.49 & 7.62 & 6.21 & \textbf{1.92} \\
JARVIS-DFT & 77.28 & 58.30 & 51.28 & 47.73 & 35.05 & \textbf{25.60} \\
\bottomrule
\end{tabular}
}
\end{table}

\subsection{Is Sharing Worth It Compared with STL?}\label{sec:budget}

\noindent\textbf{Budget-matched Comparison.} Since a gap to fully trained STL remains, we consider sharing favorable when GroupMoE achieves a lower $\Delta m\%$ than separate STL models under approximately the same total training budget. We normalize the per-epoch cost of one STL model to 1 and denote GroupMoE's normalized cost by $C_{\mathrm{GroupMoE}}$ (\Cref{fig:training-time}). For GroupMoE trained for $E=500$ epochs, the matched budget allows each of the $T$ STL models to train for approximately $E_{\mathrm{STL}}=C_{\mathrm{GroupMoE}}E/T$ epochs, and $\Delta m\%$ is computed for both approaches relative to the same fully trained STL reference. As shown in \Cref{tab:accuracy_cost}, GroupMoE achieves lower degradation than budget-matched STL on SNUMAT (1.92 vs.\ 7.63), JARVIS-DFT (25.60 vs.\ 38.15), and Materials Project (35.99 vs.\ 41.30). Allocating the available budget to one shared model yields better aggregate accuracy than training separate models for fewer epochs. The trade-off depends on the number of tasks and their affinity: more tasks increase the cost of separate models, while stronger task relationships improve sharing. SNUMAT thus provides the most favorable operating point, approaching STL accuracy while saving 75.4\% of the training cost of seven separate models at equal epochs, whereas separate models remain preferable when individual properties require STL-level accuracy.

\begin{table}[t]
\centering
\caption{Accuracy comparison under approximately matched total training budgets. The cost saving is relative to $T$ separate STL models at equal epochs; ``STL epochs'' is the per-model budget matching 500 GroupMoE epochs.}
\label{tab:accuracy_cost}
\resizebox{\columnwidth}{!}{
\begin{tabular}{lcccccc}
\toprule
\multirow{2}{*}{\textbf{Dataset}} & \textbf{Tasks} & \multirow{2}{*}{$C_{\mathrm{GroupMoE}}$} & \textbf{Cost} & \textbf{STL} & \multicolumn{2}{c}{$\Delta m\%\downarrow$} \\
\cmidrule(lr){6-7}
& ($T$) & & \textbf{saving} & \textbf{epochs} & \textbf{GroupMoE} & \textbf{Budget-matched STL} \\
\midrule
SNUMAT            & 7 & 1.72 & 75.4\% & 123 & \textbf{1.92} & 7.63 \\
JARVIS-DFT        & 5 & 1.57 & 68.6\% & 157 & \textbf{25.60} & 38.15 \\
Materials Project & 8 & 2.15 & 73.1\% & 134 & \textbf{35.99} & 41.30 \\
\bottomrule
\end{tabular}
}
\end{table}

\takeaway{Under a matched training budget, a single GroupMoE model is more accurate overall than separate STL models on all three datasets.}

\subsection{Ablation Study: Which Design Choices Matter?}\label{sec:ablation}
\textbf{Importance of Grouping.} As shown in \Cref{fig:ablation} (left) keep the two shared experts and the same total number of routed experts, so only the grouping strategy varies. Without grouping, the model suffers the largest performance drop, yielding the highest $\Delta m\%$ (4.18 on SNUMAT, 45.40 on JARVIS-DFT). Physical-chemical initialization alone improves performance by separating tasks based on domain knowledge, and the full hierarchical grouping, which further refines groups via label-space correlation, achieves the lowest $\Delta m\%$ of 1.92 and 25.60, respectively. Both stages are therefore essential.

\noindent\textbf{Importance of Shared Experts.} While group-specific experts capture specialized representations, shared experts enable knowledge transfer across groups. As shown in \Cref{fig:ablation} (right), removing shared experts leads to significant degradation across all datasets, with $\Delta m\%$ increasing by up to 51\% on JARVIS-DFT. This suggests that, despite being assigned to different groups, tasks still benefit from common representations, likely capturing universal structural or chemical patterns. 

\noindent\textbf{Grouping Thresholds.} We provide additional analysis of the grouping thresholds $\tau$ in \Cref{tab:threshold} in the appendix. Specifically, these thresholds act as interpretable cutoffs derived from the statistical task-correlation structure rather than arbitrary hyperparameters, and results on JARVIS demonstrate that the method remains robust across different threshold choices.

\takeaway{Both grouping stages (physical initialization and correlation refinement) and the shared experts are necessary. The thresholds are interpretable correlation cutoffs.}

\section{Limitations and Ethical Considerations}

\textbf{Limitations.} Our evaluation focuses on crystalline materials, where inter-property relationships can often be supported by established physical principles. Extending GroupMoE to other scientific domains, such as molecular, catalytic, or biological protein property prediction, may require different forms of domain knowledge and grouping criteria tailored to their task structures.

\noindent\textbf{Ethical Considerations.} 
This work uses only publicly available materials science databases (SNUMAT, JARVIS-DFT, and MP) with no personal or human-subject data. The proposed methods reduce the computational cost of materials characterization, with potential positive societal impact through accelerated discovery of materials. We do not foresee direct negative societal impacts.

\section{Conclusion}\label{sec:conclusion}We present the first systematic study of multi-task learning for crystal multi-property prediction across three benchmarks, 18 properties, and diverse backbones. Our analysis reveals a clear efficiency-performance trade-off and shows that no generic MTL method performs consistently across datasets. While MoE provides favorable efficiency and scalability, its task-agnostic routing limits both performance and interpretability. To address this limitation, we analyze the physical-chemical principles plus label-space correlations, and then group the properties hierarchically. We incorporate this structure into the MoE routing to develop GroupMoE. Among MTL methods, it achieves the best overall performance on all three datasets while reducing training cost by more than $3\times$ compared with separate per-property models. These results demonstrate the effectiveness of relationship-aware routing for scalable and interpretable multi-property prediction.

\section*{Generative AI Usage}
Generative AI tools were used to assist with language editing and manuscript restructuring. All research ideas, model designs, implementations, experiments, and analyses were conceived and conducted by the authors, taking full responsibility for the content.

\begin{acks}
The work of Jianan Nie and Peng Gao was supported in part by the Google Academic Research Award (GARA).
The work of Peiyao Xiao and Kaiyi Ji was partially supported by NSF grants CCF-2311274, ECCS-2326592 and CAREER2442418.
\end{acks}

\bibliographystyle{ACM-Reference-Format}

\bibliography{ref}

@book{ashcroft1976solid,
  title={Solid State Physics},
  author={Ashcroft, Neil W. and Mermin, N. David},
  year={1976},
  publisher={Holt, Rinehart and Winston},
  address={New York}
}

@inproceedings{ban2024fair,
  title={Fair resource allocation in multi-task learning},
  author={Ban, Hao and Ji, Kaiyi},
  booktitle={International Conference on Machine Learning},
  pages={2715--2731},
  organization={PMLR},
  year={2024}
}

@inproceedings{brodersen2010balanced,
  title={The balanced accuracy and its posterior distribution},
  author={Brodersen, Kay Henning and Ong, Cheng Soon and Stephan, Klaas Enno and Buhmann, Joachim M},
  booktitle={2010 20th International Conference on Pattern Recognition},
  pages={3121--3124},
  year={2010},
  organization={IEEE}
}

@article{caruana1997multitask,
  title={Multitask learning},
  author={Caruana, Rich},
  journal={Machine Learning},
  volume={28},
  number={1},
  pages={41--75},
  year={1997},
  publisher={Springer}
}

@inproceedings{chen2023mod,
  title={Mod-Squad: Designing mixtures of experts as modular multi-task learners},
  author={Chen, Zitian and Shen, Yikang and Ding, Mingyu and Chen, Zhenfang and Zhao, Hengshuang and Learned-Miller, Erik G and Gan, Chuang},
  booktitle={Proceedings of the IEEE/CVF Conference on Computer Vision and Pattern Recognition},
  pages={11828--11837},
  year={2023}
}

@article{choudhary2020joint,
  title={The joint automated repository for various integrated simulations (JARVIS) for data-driven materials design},
  author={Choudhary, Kamal and Garrity, Kevin F and Reid, Andrew CE and DeCost, Brian and Biacchi, Adam J and Hight Walker, Angela R and Trautt, Zachary and Hattrick-Simpers, Jason and Kusne, A Gilad and Centrone, Andrea and others},
  journal={npj Computational Materials},
  volume={6},
  number={1},
  pages={173},
  year={2020},
  publisher={Nature Publishing Group UK London}
}

@article{choudhary2021atomistic,
  title={Atomistic line graph neural network for improved materials property predictions},
  author={Choudhary, Kamal and DeCost, Brian},
  journal={npj Computational Materials},
  volume={7},
  number={1},
  pages={185},
  year={2021},
  publisher={Nature Publishing Group UK London}
}

@article{curtarolo2013high,
  title={The high-throughput highway to computational materials design},
  author={Curtarolo, Stefano and Hart, Gus LW and Nardelli, Marco Buongiorno and Mingo, Natalio and Sanvito, Stefano and Levy, Ohad},
  journal={Nature Materials},
  volume={12},
  number={3},
  pages={191--201},
  year={2013},
  publisher={Nature Publishing Group UK London}
}

@article{desideri2012multiple,
  title={Multiple-gradient descent algorithm (MGDA) for multiobjective optimization},
  author={D{\'e}sid{\'e}ri, Jean-Antoine},
  journal={Comptes Rendus Mathematique},
  volume={350},
  number={5-6},
  pages={313--318},
  year={2012},
  publisher={Elsevier}
}

@article{elton2018applying,
  title={Applying machine learning techniques to predict the properties of energetic materials},
  author={Elton, Daniel C and Boukouvalas, Zois and Butrico, Mark S and Fuge, Mark D and Chung, Peter W},
  journal={Scientific Reports},
  volume={8},
  number={1},
  pages={9059},
  year={2018},
  publisher={Nature Publishing Group UK London}
}

@article{fan2022m3vit,
  title={M$^3$ViT: Mixture-of-experts vision transformer for efficient multi-task learning with model-accelerator co-design},
  author={Liang, Hanxue and Fan, Zhiwen and Sarkar, Rishov and Jiang, Ziyu and Chen, Tianlong and Zou, Kai and Cheng, Yu and Hao, Cong and Wang, Zhangyang},
  journal={Advances in Neural Information Processing Systems},
  volume={35},
  pages={28441--28457},
  year={2022}
}

@article{fedus2022switch,
  title={{Switch Transformers}: Scaling to trillion parameter models with simple and efficient sparsity},
  author={Fedus, William and Zoph, Barret and Shazeer, Noam},
  journal={Journal of Machine Learning Research},
  volume={23},
  number={120},
  pages={1--39},
  year={2022}
}

@article{fifty2021efficiently,
  title={Efficiently identifying task groupings for multi-task learning},
  author={Fifty, Chris and Amid, Ehsan and Zhao, Zhe and Yu, Tianhe and Anil, Rohan and Finn, Chelsea},
  journal={Advances in Neural Information Processing Systems},
  volume={34},
  pages={27503--27516},
  year={2021}
}

@article{gong2023examining,
  title={Examining graph neural networks for crystal structures: limitations and opportunities for capturing periodicity},
  author={Gong, Sheng and Yan, Keqiang and Xie, Tian and Shao-Horn, Yang and Gomez-Bombarelli, Rafael and Ji, Shuiwang and Grossman, Jeffrey C},
  journal={Science Advances},
  volume={9},
  number={45},
  pages={eadi3245},
  year={2023},
  publisher={American Association for the Advancement of Science}
}

@article{goodall2020predicting,
  title={Predicting materials properties without crystal structure: deep representation learning from stoichiometry},
  author={Goodall, Rhys EA and Lee, Alpha A},
  journal={Nature Communications},
  volume={11},
  number={1},
  pages={6280},
  year={2020},
  publisher={Nature Publishing Group UK London}
}

@inproceedings{ito2025crystalframer,
  title={Rethinking the role of frames for {SE(3)}-invariant crystal structure modeling},
  author={Ito, Yusei and Taniai, Tatsunori and Igarashi, Ryo and Ushiku, Yoshitaka and Ono, Kanta},
  booktitle={International Conference on Learning Representations},
  year={2025}
}

@article{jain2013commentary,
  title={Commentary: The Materials Project: A materials genome approach to accelerating materials innovation},
  author={Jain, Anubhav and Ong, Shyue Ping and Hautier, Geoffroy and Chen, Wei and Richards, William Davidson and Dacek, Stephen and Cholia, Shreyas and Gunter, Dan and Skinner, David and Ceder, Gerbrand and Persson, Kristin A.},
  journal={APL Materials},
  volume={1},
  number={1},
  pages={011002},
  year={2013},
  publisher={AIP Publishing}
}

@inproceedings{jeong2025selective,
  title={Selective Task Group Updates for Multi-Task Optimization},
  author={Jeong, Wooseong and Yoon, Kuk-Jin},
  booktitle={International Conference on Learning Representations},
  year={2025}
}

@article{jha2018elemnet,
  title={ElemNet: Deep learning the chemistry of materials from only elemental composition},
  author={Jha, Dipendra and Ward, Logan and Paul, Arindam and Liao, Wei-keng and Choudhary, Alok and Wolverton, Chris and Agrawal, Ankit},
  journal={Scientific Reports},
  volume={8},
  number={1},
  pages={17593},
  year={2018},
  publisher={Nature Publishing Group UK London}
}

@article{jones2015density,
  title={Density functional theory: Its origins, rise to prominence, and future},
  author={Jones, Robert O},
  journal={Reviews of Modern Physics},
  volume={87},
  number={3},
  pages={897--923},
  year={2015},
  publisher={APS}
}

@inproceedings{kendall2018multi,
  title={Multi-task learning using uncertainty to weigh losses for scene geometry and semantics},
  author={Kendall, Alex and Gal, Yarin and Cipolla, Roberto},
  booktitle={Proceedings of the IEEE Conference on Computer Vision and Pattern Recognition},
  pages={7482--7491},
  year={2018}
}

@article{kim2020band,
  title={A band-gap database for semiconducting inorganic materials calculated with hybrid functional},
  author={Kim, Sangtae and Lee, Miso and Hong, Changho and Yoon, Youngchae and An, Hyungmin and Lee, Dongheon and Jeong, Wonseok and Yoo, Dongsun and Kang, Youngho and Youn, Yong and Han, Seungwu},
  journal={Scientific Data},
  volume={7},
  number={1},
  pages={387},
  year={2020},
  publisher={Nature Publishing Group UK London}
}

@article{koelling1977technique,
  title={A technique for relativistic spin-polarised calculations},
  author={Koelling, DD and Harmon, BN},
  journal={Journal of Physics C: Solid State Physics},
  volume={10},
  number={16},
  pages={3107--3114},
  year={1977},
  publisher={IOP Publishing}
}

@inproceedings{li2024scalable,
  title={Scalable Multitask Learning Using Gradient-based Estimation of Task Affinity},
  author={Li, Dongyue and Sharma, Aneesh and Zhang, Hongyang R},
  booktitle={Proceedings of the 30th ACM SIGKDD Conference on Knowledge Discovery and Data Mining},
  pages={1542--1553},
  year={2024}
}

@inproceedings{lin2023efficient,
  title={Efficient approximations of complete interatomic potentials for crystal property prediction},
  author={Lin, Yuchao and Yan, Keqiang and Luo, Youzhi and Liu, Yi and Qian, Xiaoning and Ji, Shuiwang},
  booktitle={International Conference on Machine Learning},
  pages={21260--21287},
  year={2023},
  organization={PMLR}
}

@inproceedings{liu2019end,
  title={End-to-end multi-task learning with attention},
  author={Liu, Shikun and Johns, Edward and Davison, Andrew J},
  booktitle={Proceedings of the IEEE/CVF Conference on Computer Vision and Pattern Recognition},
  pages={1871--1880},
  year={2019}
}

@article{liu2021conflict,
  title={Conflict-averse gradient descent for multi-task learning},
  author={Liu, Bo and Liu, Xingchao and Jin, Xiaojie and Stone, Peter and Liu, Qiang},
  journal={Advances in Neural Information Processing Systems},
  volume={34},
  pages={18878--18890},
  year={2021}
}

@article{liu2024deepseek,
  title={{DeepSeek-V2}: A strong, economical, and efficient mixture-of-experts language model},
  author={Liu, Aixin and Feng, Bei and Wang, Bin and Wang, Bingxuan and Liu, Bo and Zhao, Chenggang and Deng, Chengqi and Ruan, Chong and Dai, Damai and Guo, Daya and others},
  journal={arXiv preprint arXiv:2405.04434},
  year={2024}
}

@article{louis2020graph,
  title={Graph convolutional neural networks with global attention for improved materials property prediction},
  author={Louis, Steph-Yves and Zhao, Yong and Nasiri, Alireza and Wang, Xiran and Song, Yuqi and Liu, Fei and Hu, Jianjun},
  journal={Physical Chemistry Chemical Physics},
  volume={22},
  number={32},
  pages={18141--18148},
  year={2020},
  publisher={Royal Society of Chemistry}
}

@article{maaten2008visualizing,
  title={Visualizing data using t-SNE},
  author={Maaten, Laurens van der and Hinton, Geoffrey},
  journal={Journal of Machine Learning Research},
  volume={9},
  number={86},
  pages={2579--2605},
  year={2008}
}

@inproceedings{maninis2019attentive,
  title={Attentive single-tasking of multiple tasks},
  author={Maninis, Kevis-Kokitsi and Radosavovic, Ilija and Kokkinos, Iasonas},
  booktitle={Proceedings of the IEEE/CVF Conference on Computer Vision and Pattern Recognition},
  pages={1851--1860},
  year={2019}
}

@article{meredig2014combinatorial,
  title={Combinatorial screening for new materials in unconstrained composition space with machine learning},
  author={Meredig, Bryce and Agrawal, Ankit and Kirklin, Scott and Saal, James E and Doak, Jeff W and Thompson, A. and Zhang, Kunpeng and Choudhary, Alok and Wolverton, Christopher},
  journal={Physical Review B},
  volume={89},
  number={9},
  pages={094104},
  year={2014},
  publisher={APS}
}

@inproceedings{navon2022multi,
  title={Multi-task learning as a bargaining game},
  author={Navon, Aviv and Shamsian, Aviv and Achituve, Idan and Maron, Haggai and Kawaguchi, Kenji and Chechik, Gal and Fetaya, Ethan},
  booktitle={International Conference on Machine Learning},
  pages={16428--16446},
  organization={PMLR},
  year={2022}
}

@article{nie2025recinet,
  title={{ReciNet}: Reciprocal space-aware long-range modeling for crystalline property prediction},
  author={Nie, Jianan and Xiao, Peiyao and Ji, Kaiyi and Gao, Peng},
  journal={Transactions on Machine Learning Research},
  year={2026}
}

@book{peter2010fundamentals,
  title={Fundamentals of Semiconductors: Physics and Materials Properties},
  author={Yu, Peter Y. and Cardona, Manuel},
  year={2010},
  publisher={Springer Science \& Business Media}
}

@article{ramprasad2017machine,
  title={Machine learning in materials informatics: recent applications and prospects},
  author={Ramprasad, Rampi and Batra, Rohit and Pilania, Ghanshyam and Mannodi-Kanakkithodi, Arun and Kim, Chiho},
  journal={npj Computational Materials},
  volume={3},
  number={1},
  pages={54},
  year={2017},
  publisher={Nature Publishing Group UK London}
}

@article{rupp2012fast,
  title={Fast and accurate modeling of molecular atomization energies with machine learning},
  author={Rupp, Matthias and Tkatchenko, Alexandre and M{\"u}ller, Klaus-Robert and von Lilienfeld, O Anatole},
  journal={Physical Review Letters},
  volume={108},
  number={5},
  pages={058301},
  year={2012},
  publisher={APS}
}

@article{schutt2017schnet,
  title={SchNet: A continuous-filter convolutional neural network for modeling quantum interactions},
  author={Sch{\"u}tt, Kristof and Kindermans, Pieter-Jan and Sauceda Felix, Huziel Enoc and Chmiela, Stefan and Tkatchenko, Alexandre and M{\"u}ller, Klaus-Robert},
  journal={Advances in Neural Information Processing Systems},
  volume={30},
  year={2017}
}

@article{sener2018multi,
  title={Multi-task learning as multi-objective optimization},
  author={Sener, Ozan and Koltun, Vladlen},
  journal={Advances in Neural Information Processing Systems},
  volume={31},
  year={2018}
}

@article{setyawan2010high,
  title={High-throughput electronic band structure calculations: Challenges and tools},
  author={Setyawan, Wahyu and Curtarolo, Stefano},
  journal={Computational Materials Science},
  volume={49},
  number={2},
  pages={299--312},
  year={2010},
  publisher={Elsevier}
}

@inproceedings{shazeer2017outrageously,
  title={Outrageously large neural networks: The sparsely-gated mixture-of-experts layer},
  author={Shazeer, Noam and Mirhoseini, Azalia and Maziarz, Krzysztof and Davis, Andy and Le, Quoc and Hinton, Geoffrey and Dean, Jeff},
  booktitle={International Conference on Learning Representations},
  year={2017}
}

@article{sun2016thermodynamic,
  title={The thermodynamic scale of inorganic crystalline metastability},
  author={Sun, Wenhao and Dacek, Stephen T and Ong, Shyue Ping and Hautier, Geoffroy and Jain, Anubhav and Richards, William D and Gamst, Anthony C and Persson, Kristin A and Ceder, Gerbrand},
  journal={Science Advances},
  volume={2},
  number={11},
  pages={e1600225},
  year={2016},
  publisher={American Association for the Advancement of Science}
}

@inproceedings{tang2020progressive,
  title={Progressive layered extraction ({PLE}): A novel multi-task learning ({MTL}) model for personalized recommendations},
  author={Tang, Hongyan and Liu, Junning and Zhao, Ming and Gong, Xudong},
  booktitle={Proceedings of the 14th ACM Conference on Recommender Systems},
  pages={269--278},
  year={2020}
}

@inproceedings{taniai2024crystalformer,
  title={Crystalformer: infinitely connected attention for periodic structure encoding},
  author={Taniai, Tatsunori and Igarashi, Ryo and Suzuki, Yuta and Chiba, Naoya and Saito, Kotaro and Ushiku, Yoshitaka and Ono, Kanta},
  booktitle={International Conference on Learning Representations},
  year={2024}
}

@article{tran2009accurate,
  title={Accurate band gaps of semiconductors and insulators with a semilocal exchange-correlation potential},
  author={Tran, Fabien and Blaha, Peter},
  journal={Physical Review Letters},
  volume={102},
  number={22},
  pages={226401},
  year={2009},
  publisher={APS}
}

@article{wang2021compositionally,
  title={Compositionally restricted attention-based network for materials property predictions},
  author={Wang, Anthony Yu-Tung and Kauwe, Steven K and Murdock, Ryan J and Sparks, Taylor D},
  journal={npj Computational Materials},
  volume={7},
  number={1},
  pages={77},
  year={2021},
  publisher={Nature Publishing Group UK London}
}

@article{xiao2023direction,
  title={Direction-oriented multi-objective learning: Simple and provable stochastic algorithms},
  author={Xiao, Peiyao and Ban, Hao and Ji, Kaiyi},
  journal={Advances in Neural Information Processing Systems},
  volume={36},
  pages={4509--4533},
  year={2023}
}

@inproceedings{xiao2025ldc,
  title={LDC-MTL: Balancing Multi-Task Learning through Scalable Loss Discrepancy Control},
  author={Xiao, Peiyao and Dong, Chaosheng and Zou, Shaofeng and Ji, Kaiyi},
  booktitle={European Conference on Computer Vision},
  pages={201--218},
  organization={Springer},
  year={2026}
}

@article{xie2018crystal,
  title={Crystal graph convolutional neural networks for an accurate and interpretable prediction of material properties},
  author={Xie, Tian and Grossman, Jeffrey C},
  journal={Physical Review Letters},
  volume={120},
  number={14},
  pages={145301},
  year={2018},
  publisher={APS}
}

@article{yan2022periodic,
  title={Periodic graph transformers for crystal material property prediction},
  author={Yan, Keqiang and Liu, Yi and Lin, Yuchao and Ji, Shuiwang},
  journal={Advances in Neural Information Processing Systems},
  volume={35},
  pages={15066--15080},
  year={2022}
}

@inproceedings{yan2024complete,
  title={Complete and efficient graph transformers for crystal material property prediction},
  author={Yan, Keqiang and Fu, Cong and Qian, Xiaofeng and Qian, Xiaoning and Ji, Shuiwang},
  booktitle={International Conference on Learning Representations},
  year={2024}
}

@article{yu2020gradient,
  title={Gradient surgery for multi-task learning},
  author={Yu, Tianhe and Kumar, Saurabh and Gupta, Abhishek and Levine, Sergey and Hausman, Karol and Finn, Chelsea},
  journal={Advances in Neural Information Processing Systems},
  volume={33},
  pages={5824--5836},
  year={2020}
}

\appendix

\begin{table*}[t]
\centering
\caption{Statistics of all datasets with physical meaning description and task type. The numbers are the labeled crystals per property; a dash marks a property that is not used from that dataset.}
\label{tab:data_statistics}
\resizebox{0.75\textwidth}{!}{
\begin{tabular}{l l l c c c}
\toprule
\multirow{2}{*}{\bf Property} & \multirow{2}{*}{\bf Task type} & \multirow{2}{*}{\bf Physical Meaning Description} & \multicolumn{3}{c}{\bf Dataset} \\
\cmidrule(r){4-6}
& & & \bf SNUMAT & \bf JARVIS-DFT & \bf Materials Project \\
\midrule
Bandgap &  Regression & Electronic bandgap value & - & - & 139,367  \\
Bandgap (OPT) & Regression & Bandgap using OPT functional & -  & 55,722 & - \\
Bandgap (MBJ) & Regression & Bandgap using MBJ functional & - & 18,171 & -  \\
Bandgap GGA & Regression & Calculated fundamental band gap in GGA & 10,481 & - & -  \\
Bandgap HSE & Regression & Calculated fundamental band gap in HSE & 10,481 & - & -  \\
Bandgap GGA Optical & Regression & Calculated direct band gap in GGA & 10,481 & - & -  \\
Bandgap HSE Optical & Regression & Calculated direct band gap in HSE & 10,481 & - & -  \\
FEPA & Regression & Formation energy per atom & - & 55,722 & 139,367  \\
Efinal & Regression & Final energy per atom & - & - & 139,367  \\
Etotal & Regression & Total energy per atom & - & 55,722 & -   \\
Ehull & Regression & Energy above hull & - & 55,370 & 139,285  \\
Efermi & Regression & Fermi level energy & - & - & 139,309  \\
Density & Regression & Mass density & - & - & 139,367 \\
VPA & Regression & Volume per atom & - & - & 139,367  \\
M & Regression & Total magnetization per formula & - & - & 139,367  \\
Is Direct & Classification  & Type of band gap in GGA (direct or indirect) & 10,481 & - & -  \\
Is Direct HSE & Classification & Type of band gap in HSE (direct or indirect) & 10,481 & - & -  \\
SOC & Classification & Spin-orbit coupling (True or False) & 10,481 & - & -  \\
\bottomrule
\end{tabular}
}
\end{table*}

\begin{table*}[t]
\centering
\caption{\label{tab:mp_results} Performance comparison on the Materials Project dataset. Regression tasks use the test MAE (lower is better).}
\resizebox{0.70\textwidth}{!}{
\begin{tabular}{lccccccccc}
\toprule
\multirow{2}{*}{\textbf{Methods}}
& \textbf{Bandgap}$\downarrow$
& \textbf{Efermi}$\downarrow$
& \textbf{Ehull}$\downarrow$
& \textbf{Efinal}$\downarrow$
& \textbf{FEPA}$\downarrow$
& \textbf{Density}$\downarrow$
& \textbf{VPA}$\downarrow$
& \textbf{M}$\downarrow$
& \multirow{2}{*}{$\Delta m\%$$\downarrow$} \\
\cmidrule(lr){2-9}
& eV & eV & eV/atom & eV/atom & eV/atom & g/cm$^3$ & \AA$^3$/atom & $\mu_B$/f.u. & \\
\midrule
STL & 0.206 & 0.320 & 0.024 & 0.042 & 0.020 & 0.031 & 0.315 & 1.053 &  \\
\midrule
LS & 0.196 & 0.317 & 0.026 & 0.061 & 0.032 & 0.066 & 0.669 & 1.090 & 42.08 \\
UW & 0.191 & \textbf{0.314} & 0.025 & 0.062 & \textbf{0.031} & \textbf{0.058} & 0.619 & 1.094 & 36.87 \\
\midrule
MGDA & 0.190 & 0.321 & 0.025 & 0.069 & 0.033 & 0.064 & 0.609 & 1.055 & 44.50 \\
CAGrad & 0.192 & 0.319 & \textbf{0.024} & 0.063 & 0.034 & 0.066 & 0.669 & 1.067 & 43.75\\
\midrule
Sparse MoE & 0.194 & 0.319 & 0.025 & 0.061 & 0.033 & 0.063 & 0.831 & 1.082 & 48.51\\
\rowcolor{groupgray}
GroupMoE (\textbf{ours}) & \textbf{0.188} & 0.324 & \textbf{0.024} & \textbf{0.058} & 0.036 & 0.065 & \textbf{0.499} & \textbf{1.045} & \colorbox[RGB]{204, 229, 255}{\textbf{35.99}} \\
\bottomrule
\end{tabular}
}
\end{table*}

\section{Dataset Details}\label{appendix:dataset}
\Cref{tab:data_statistics} lists the task type, the physical meaning, and the number of labeled crystals of every property.

\noindent\textbf{Label Distributions.} On SNUMAT, the mean bandgaps are 1.77 and 2.86~eV (GGA and HSE, fundamental) and 2.40 and 3.53~eV (optical); 71.8\% of the gaps are indirect under HSE, and 1.2\% of the materials are positive for spin-orbit coupling. On JARVIS-DFT, formation energies center at $-0.83$~eV/atom ($\sigma=1.08$) and the OPT bandgap (mean 0.69~eV) peaks near zero. On Materials Project, band gaps concentrate below 2~eV (mean 1.06~eV), formation energies center at $-1.42$~eV/atom, and most materials are non-magnetic.

\section{Additional Results}\label{app:results}

\begin{table}[t]
\caption{Grouping assignments across datasets.}
\label{tab:groupingassignment}
\centering
\resizebox{\columnwidth}{!}{
\begin{tabular}{lccc}
    \toprule
    Group & SNUMAT & JARVIS-DFT & Materials Project \\
    \midrule
    \multirow{2}{*}{G1}
        & Eg\_GGA, Eg\_HSE,
        & Eg\_MBJ, Eg\_OPT,
        & Eg, Efinal, \\
        & Eg\_GGA\_optical, Eg\_HSE\_optical
        & FEPA
        & FEPA\\
    G2 & Is\_direct, Is\_direct\_HSE & Etotal, Ehull & Efermi, Density \\
    G3 & SOC & -- & Ehull, VPA \\
    G4 & -- & -- & M \\
    \bottomrule
\end{tabular}
}
\end{table}

\begin{figure}[b]
\centering
\includegraphics[width=\columnwidth]{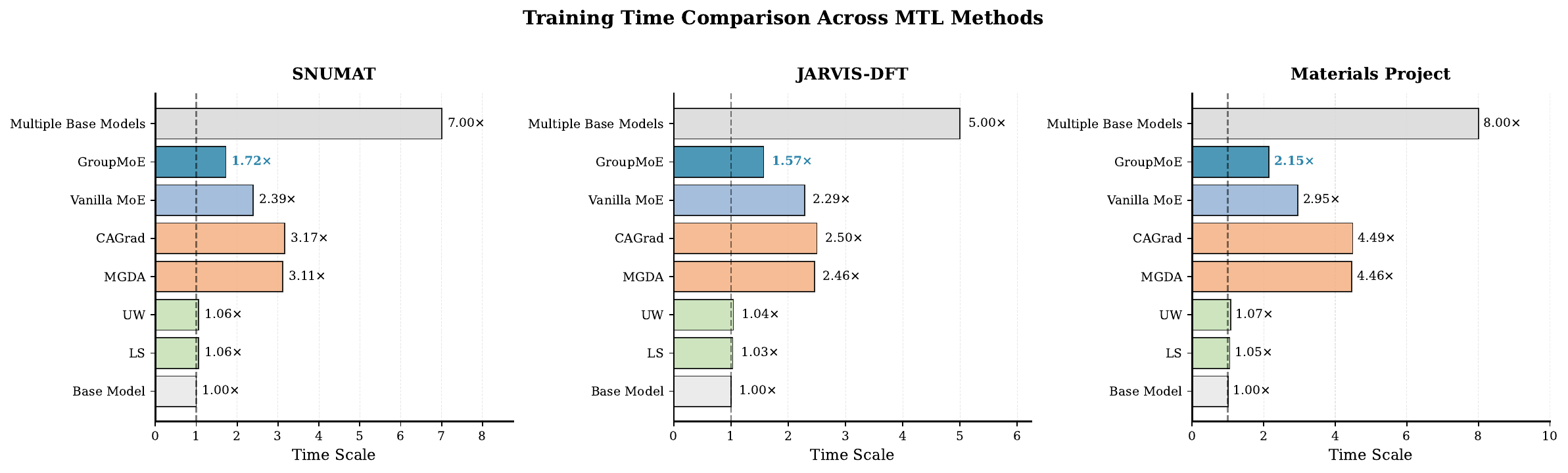}
\caption{Training time per epoch relative to the single-task base model (1.00$\times$).}
\Description{Three horizontal bar charts, one per dataset, of the training time per epoch relative to a single base model. GroupMoE takes 1.72, 1.57, and 2.15 times the base model on SNUMAT, JARVIS-DFT, and Materials Project. MGDA and CAGrad take between 2.46 and 4.49 times, sparse MoE between 2.29 and 2.95 times, LS and UW about 1.05 times, and training one base model per task takes 7, 5, and 8 times.}
\label{fig:training-time}
\end{figure}

\textbf{Materials Project.} On the Materials Project dataset (\Cref{tab:mp_results}), GroupMoE obtains the best overall performance with a $\Delta m\%$ of 35.99, ahead of UW (36.87) and sparse MoE (48.51). Among MTL methods, it is best or tied (Ehull) on 5 of the 8 tasks: bandgap, Ehull, Efinal, VPA, and M.

\begin{figure*}[t]
    \centering
    \includegraphics[width=0.95\textwidth]{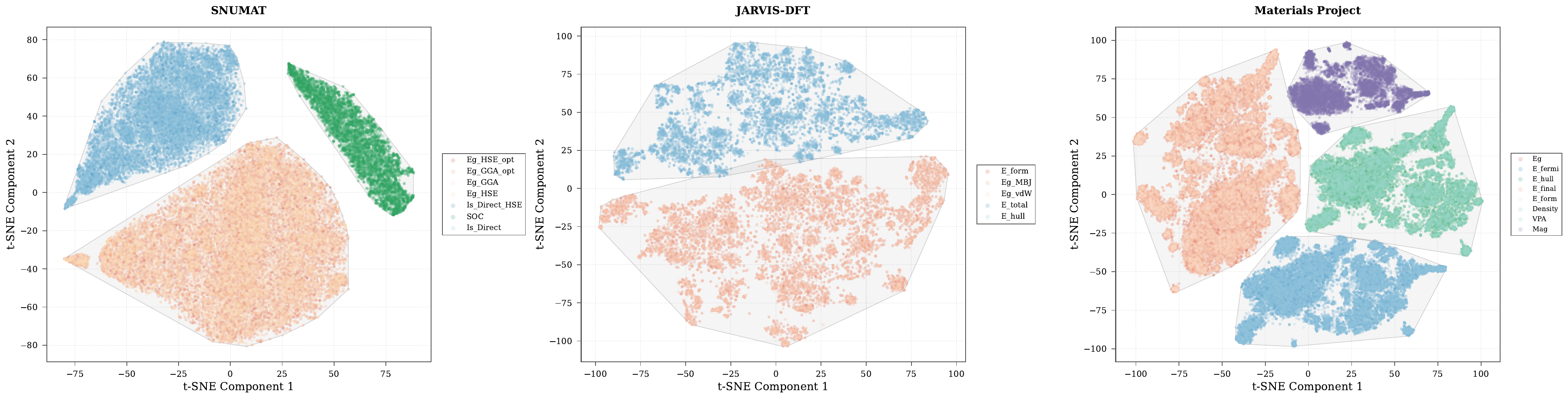}
    \caption{t-SNE visualization of learned task embeddings on SNUMAT (left; 7 tasks, 3 groups), JARVIS-DFT (middle; 5 tasks, 2 groups), and Materials Project (right; 8 tasks, 4 groups). Points are colored by task and gray lines indicate group boundaries.}
    \Description{Three t-SNE scatter plots of learned task embeddings, one each for SNUMAT, JARVIS-DFT, and Materials Project. Points are colored by task and form clusters that follow the prescribed task groups, with some overlap between the two JARVIS-DFT groups.}
    \label{fig:tsne_combined}
\end{figure*}

\noindent\textbf{Random Seeds.} \Cref{tab:seeds} reports three GroupMoE runs with different random seeds. Every run attains a lower $\Delta m\%$ and a lower MR than all baselines in \Cref{tab:snumat_results,tab:jarvis_results}. The direction of transfer is mostly stable: on JARVIS-DFT, both bandgaps improve over STL and the three energy tasks degrade in every run; on SNUMAT, SOC improves and the four bandgap tasks degrade in every run, while the two direct/indirect classification tasks vary in sign.

\noindent\textbf{Grouping Thresholds.} \Cref{tab:threshold} reports JARVIS-DFT performance under three settings of the refinement thresholds $(\bar{\tau}, \underline{\tau})$. GroupMoE attains $\Delta m\%$ values between 25.60 and 35.11, all lower than every baseline in \Cref{tab:jarvis_results}; the setting used in the main experiments, $(0.5, 0.4)$, performs best.

\begin{table}[t]
\centering
\caption{Performance comparison on five tasks from the JARVIS-DFT dataset with different thresholds.}
\label{tab:threshold}
\resizebox{\columnwidth}{!}{
\begin{tabular}{lcccccc}
\toprule
\multirow{2}{*}{$\bf\bar{\tau},\underline{\tau}$}
& \textbf{FEPA}$\downarrow$
& \textbf{Bandgap (MBJ)}$\downarrow$
& \textbf{Bandgap (OPT)}$\downarrow$
& \textbf{Etotal}$\downarrow$
& \textbf{Ehull}$\downarrow$
& \multirow{2}{*}{$\Delta m\%$$\downarrow$} \\
\cmidrule(lr){2-6}
& eV/atom & eV & eV & eV/atom & eV & \\
\midrule
0.4, 0.4 & 0.048 & 0.213 & 0.125 & 0.041 & 0.075 & 35.11 \\
0.5, 0.6 & 0.034 & 0.230 & 0.120 & 0.048 & 0.074 & 28.47\\
0.5, 0.4 & 0.034 & 0.213 & 0.112 & 0.047 & 0.072 & 25.60 \\
\bottomrule
\end{tabular}
}
\end{table}

\section{Experimental Details}\label{app:exp-details}
\textbf{GroupMoE.} For all datasets, we train for 500 epochs using the AdamW optimizer with a weight decay of $10^{-4}$. The batch size is 64 for SNUMAT and JARVIS-DFT and 128 for Materials Project, and the learning rate is $6 \times 10^{-4}$ for SNUMAT, $1 \times 10^{-3}$ for JARVIS-DFT, and $2 \times 10^{-4}$ for Materials Project. We use 6 experts per group with top-$K=3$ routing and 2 shared experts across all groups. The number of groups is determined by \Cref{alg:grouping}: 3 for SNUMAT, 2 for JARVIS-DFT, and 4 for Materials Project (\Cref{tab:groupingassignment}).

\begin{table}[t!]
\centering
\caption{Performance of MTL methods with eComFormer as the backbone on the JARVIS-DFT dataset.}
\label{tab:jarvis_results2}
\resizebox{\columnwidth}{!}{
\begin{tabular}{lcccccc}
\toprule
\multirow{2}{*}{\textbf{Methods}}
& \textbf{FEPA}$\downarrow$
& \textbf{Bandgap (MBJ)}$\downarrow$
& \textbf{Bandgap (OPT)}$\downarrow$
& \textbf{Etotal}$\downarrow$
& \textbf{Ehull}$\downarrow$
& \multirow{2}{*}{$\Delta m\%$$\downarrow$} \\
\cmidrule(lr){2-6}
& eV/atom & eV & eV & eV/atom & eV & \\
\midrule
eComFormer+LS & 0.0405 & 0.2184 & 0.1182 & 0.0676 & 0.0833 & 51.82	\\
eComFormer+UW & 0.0373 & 0.2230 & 0.1184 & 0.0616 & 0.0768 & 42.71	\\
eComFormer+MGDA & 0.0399 & 0.2107 & 0.1124 & 0.0604 & 0.0794 & 42.85 \\
eComFormer+CAGrad & 0.0403 & 0.2057 & 0.1114 & 0.0629 & 0.0812 & 45.17\\
\midrule
eComFormer+GroupMoE (\textbf{ours})	& 0.0366 & 0.2232 & 0.1156	& 0.0543 & 0.0746 & \colorbox[RGB]{204, 229, 255}{\textbf{35.05}}\\
\bottomrule
\end{tabular}
}
\end{table}

\noindent\textbf{MTL Baselines.} The scalarization and gradient-manipulation baselines use the same backbone as GroupMoE and are trained for 500 epochs with AdamW and a one-cycle schedule (2{,}000 warm-up steps). Within each dataset they share the same hyperparameters: a learning rate of $6\times10^{-4}$, a weight decay of $10^{-4}$, and a dropout of 0.2 on SNUMAT and JARVIS-DFT, and a learning rate of $2\times10^{-4}$, a weight decay of $10^{-4}$, and no dropout on Materials Project. These learning rates follow a brief search: higher rates caused divergence (e.g., CAGrad at $10^{-3}$ on JARVIS-DFT), while lower rates did not improve convergence.

\begin{table}[t]
\centering
\caption{GroupMoE over three random seeds (mean $\pm$ sample standard deviation). MR ranks each run against the seven MTL baselines of \Cref{tab:snumat_results,tab:jarvis_results}. $^{\dagger}$Run in the main tables.}
\label{tab:seeds}
\resizebox{0.8\columnwidth}{!}{
\begin{tabular}{llcccc}
\toprule
\textbf{Dataset} & \textbf{Metric} & \textbf{Seed 0} & \textbf{Seed 1} & \textbf{Seed 2} & \textbf{Mean $\pm$ Std} \\
\midrule
\multirow{2}{*}{SNUMAT} & $\Delta m\%\downarrow$ & 1.92$^{\dagger}$ & 1.71 & 1.52 & $1.72\pm0.20$ \\
 & MR$\downarrow$ & 1.50 & 1.29 & 1.00 & $1.26\pm0.25$ \\
\midrule
\multirow{2}{*}{JARVIS-DFT} & $\Delta m\%\downarrow$ & 29.47 & 28.18 & 25.60$^{\dagger}$ & $27.75\pm1.97$ \\
 & MR$\downarrow$ & 1.50 & 1.40 & 1.20 & $1.37\pm0.15$ \\
\bottomrule
\end{tabular}
}
\end{table}

\noindent\textbf{Model Selection.} Hyperparameters are selected by grid search on validation performance; for example, the learning-rate grid includes $\{2,4,6,8\}\times10^{-4}$. After fixing the hyperparameters, a single checkpoint is used to evaluate all tasks on the test set.

\noindent\textbf{Training Time.} \Cref{fig:training-time} compares the training time per epoch across MTL methods, normalized to the single-task base model (ReciNet). GroupMoE incurs a moderate overhead ($1.72\times$, $1.57\times$, and $2.15\times$ on SNUMAT, JARVIS-DFT, and Materials Project), mainly from the MoE routing mechanism. It is cheaper than MGDA and CAGrad ($2.46$--$4.49\times$, due to per-task gradient computation) and over $3\times$ faster than training a separate base model per task.

\section{Task Correlations and Learned Embeddings}\label{sec:interpretability}
\Cref{fig:task_correlations} visualizes the label-space correlations analyzed in \Cref{sec:EDA}. For \Cref{fig:tsne_combined}, we extract the features after the message-passing layers of the trained GroupMoE and project them with t-SNE~\citep{maaten2008visualizing}. The projections form clusters that align with the prescribed task groups: on SNUMAT, the four bandgap tasks are separated from the direct/indirect classification tasks and SOC; JARVIS-DFT shows two primary clusters with some overlap; and Materials Project shows a four-group structure.

\end{document}